%% file: iclr2027_conference.tex
\documentclass{article}
\usepackage{iclr2027_conference,times}
\input{math_commands.tex}

\definecolor{iclrblue}{rgb}{0.21,0.49,0.74}
\usepackage[pagebackref,breaklinks,colorlinks,allcolors=iclrblue]{hyperref}
\usepackage{url}
\usepackage{amsmath,amssymb}
\usepackage{graphicx}
\usepackage{algorithm}
\usepackage{algpseudocode}
\usepackage{booktabs}
\usepackage{multirow}
\usepackage{placeins}
\hypersetup{hypertexnames=false}


\AddToHook{env/table/begin}{\setlength{\belowcaptionskip}{6pt}}

\newcommand{\ql}[1]{#1}

\title{Fast Active Reconstruction by Omnidirectional View}

\author{%
\begin{tabular}[t]{@{}c@{}}
Hao Hu$^{1,2*}$ \quad Boyang Lan$^{1,3*}$ \quad Weibo Yao$^{1,4}$ \quad Yuhang Zhang$^{1\ddagger}$\\[2pt]
Xiaolin Tang$^{1\ddagger}$ \quad Jason Li$^{5}$ \quad Lai Jiang$^{3}$ \quad Lu Qi$^{1,6\dagger}$\\[6pt]
{\normalsize\normalfont $^{1}$Insta360 Research \quad $^{2}$Beijing Institute of Technology \quad $^{3}$Beihang University}\\[2pt]
{\normalsize\normalfont $^{4}$South China University of Technology \quad $^{5}$Nanyang Technological University \quad $^{6}$Wuhan University}\\[4pt]
{\normalsize\normalfont $^{*}$Equal contribution \quad $^{\dagger}$Corresponding author \quad $^{\ddagger}$Project leader}%
\end{tabular}%
}

\iclrfinalcopy
\begin{document}

\maketitle
\pagestyle{plain}
\thispagestyle{plain}

\vspace{-0.5em}
\begin{figure}[H]
  \centering
  \includegraphics[width=\linewidth]{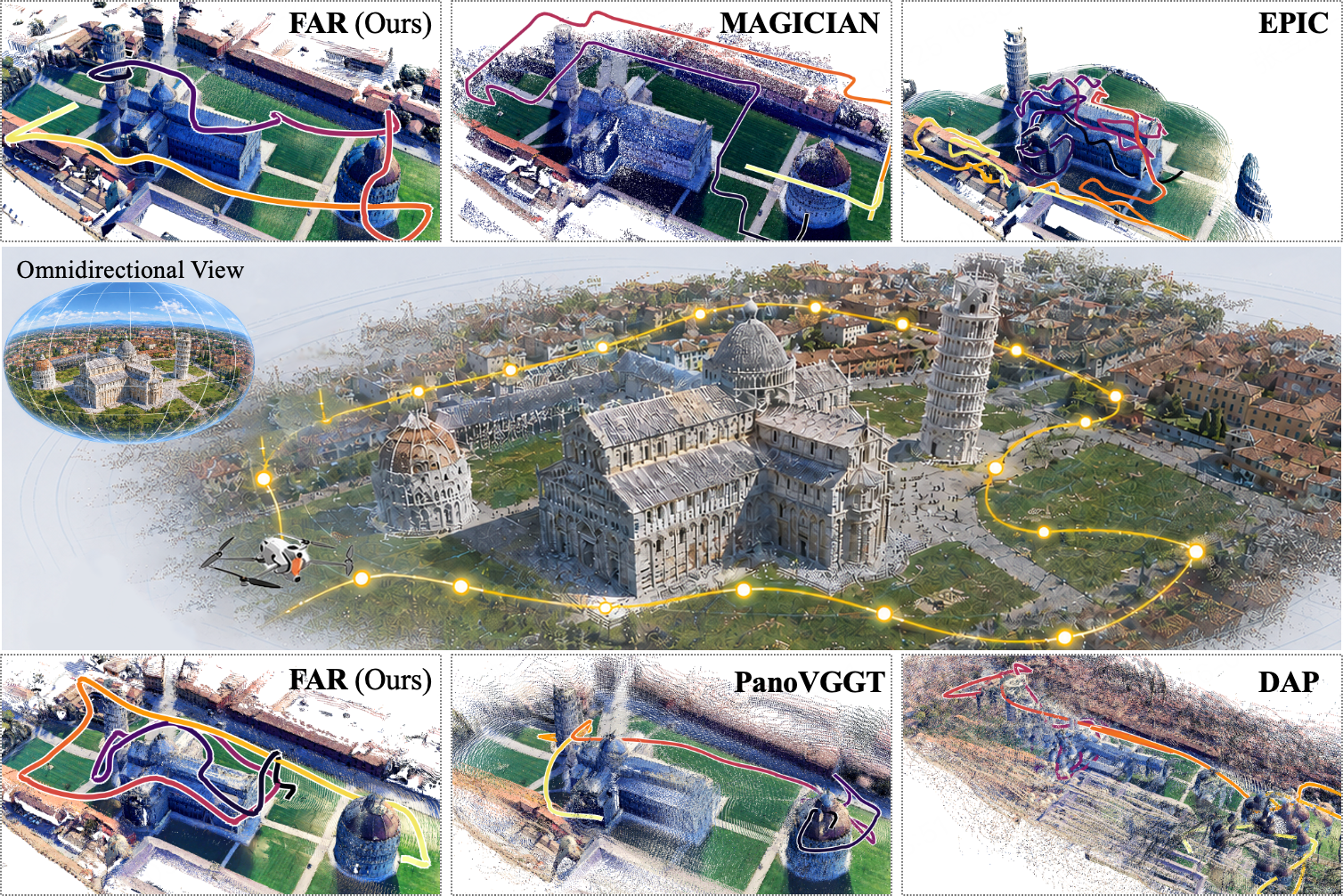}
\caption{\textbf{Fast Active Reconstruction (FAR).} Controlled comparisons of planning and reconstruction on Pisa. Top: FAR, MAGICIAN, and EPIC planning on the same ground-truth depth. Bottom: the FAR planner driven by depth from our reconstruction model, PanoVGGT, and DAP.}
  \label{fig:teaser}
\end{figure}
\vspace{-0.5em}

\begin{abstract}

In this work, we explore panoramic vision for fast active reconstruction, leveraging its omnidirectional observations to enable efficient UAV-based 3D scanning beyond existing perspective-based methods that require frequent camera adjustments due to their limited fields of view.
%
%
Specifically, we propose FAR, a closed-loop perception--planning--capture framework with two key components.
A Spherical Ray Adapter (SRA) incorporates synchronized camera poses into perspective-based VGGT-$\Omega$, enabling streaming metric panoramic depth prediction with cross-window consistency.
Adaptive Initialization automatically configures planning parameters from the scene scale for efficient exploration across diverse environments.
To support systematic evaluation, we further develop a unified panoramic simulation platform with real-time point-cloud output and standardized planner interfaces, and construct a large-scale benchmark with panoramic observations, accurate poses, and ground-truth geometry.
Extensive experiments show that FAR outperforms existing methods in both planning and reconstruction; with RGB panoramas only, it reaches $83.3\%$ coverage with a $1017$\,m mean path, exceeding MAGICIAN with ground-truth depth ($79.4\%$, $1400$\,m).
The proposed simulator, benchmark, and models are released at \url{https://github.com/Insta360-Research-Team/FAR}.

%
%
%
\end{abstract}

\section{Introduction}
\label{sec:introduction}
Active reconstruction aims at autonomously acquiring informative observations to efficiently reconstruct unknown 3D environments.
Among various applications, UAV-based scanning~\citep{zhou2021fuel,geng2024epic,guedon2023macarons} is a representative active reconstruction task, where the 3D mobility of UAVs provides substantial freedom for active viewpoint selection.

Despite remarkable progress, existing active mapping methods rely mainly on perspective cameras or range sensors with limited fields of view and address active capture through exploration, coverage estimation, or utility prediction~\citep{zhou2021fuel,geng2024epic,guedon2023macarons,li2026magician}. 
Their limited fields of view require frequent adjustments of camera position and orientation, introducing substantial overhead and hindering fast active reconstruction, i.e., high coverage per meter flown, in large-scale outdoor scenes.

An intuitive solution is to adopt omnidirectional sensing~\citep{wang2026palm} and adapt existing perspective-based active reconstruction modules to panoramic observations.
However, such an adaptation is non-trivial on both the perception and planning sides.
Specifically, streaming panoramic reconstruction requires stable and metric geometric prediction over time from perspective-trained backbones, while noisy predicted point clouds and the scale variation of outdoor scenes make fixed planning configurations inefficient.
Moreover, a comprehensive benchmark remains lacking, as existing panoramic simulators such as AirSim360~\citep{ge2025airsim360} do not support closed-loop active reconstruction, which requires online interaction among perception, planning, and acquisition.

To address these challenges, we propose FAR, a closed-loop perception--planning--capture framework for fast active reconstruction with panoramic vision, which consists of two core modules: a Spherical Ray Adapter (SRA) for panoramic perception and Adaptive Initialization for view planning.
SRA incorporates synchronized camera poses into perspective-based VGGT-\(\Omega\), and its depth is aligned to metric scale and refined in a persistent voxel map inspired by AMB3R~\citep{wang2026amb3r}, enabling streaming metric panoramic geometry with cross-window consistency.
Meanwhile, Adaptive Initialization derives the scene scale from the given task boundary and automatically configures planning parameters, such as voxel resolution and viewpoint-sampling radius.

To support systematic evaluation, we further develop a unified simulation platform and construct FAR26, a large-scale benchmark with panoramic observations, accurate poses, and ground-truth geometry.
Compared with AirSim360~\citep{ge2025airsim360}, our platform further supports real-time point-cloud output and a standardized planner interface for closed-loop active reconstruction.
Experiments on $11$ Macarons++ scenes and FAR26 show that FAR outperforms existing planners and geometry models; with RGB panoramas only, it reaches $83.3\%$ coverage with a $1017$\,m mean path, exceeding MAGICIAN with ground-truth depth ($79.4\%$, $1400$\,m; Figure~\ref{fig:teaser}).

Our main contributions are as follows:

\begin{itemize}
    \item We propose FAR, a closed-loop perception--planning--capture framework for fast active reconstruction with panoramic vision, leveraging omnidirectional observations to enable efficient UAV-based acquisition in large-scale outdoor scenes.

    \item We introduce two key components: SRA, which enables streaming metric panoramic geometry prediction with cross-window consistency, and Adaptive Initialization, which automatically configures planning parameters according to scene scale.

    \item We build a unified simulation platform and FAR26, a large-scale benchmark for panoramic active reconstruction, with real-time point-cloud output and standardized planner interaction. Experiments on diverse outdoor scenes demonstrate the effectiveness of FAR.
\end{itemize}

\section{Related Work}
\label{sec:related-work}

\subsection{UAV Active Mapping and View Planning}

UAV mapping has evolved from frontier- and sampling-based exploration~\citep{yamauchi1997frontier,cieslewski2017rapid,bircher2016nbvp} to hierarchical systems with incremental frontiers, global route ordering, and local viewpoint refinement~\citep{zhou2021fuel} on probabilistic volumetric maps~\citep{hornung2013octomap}. Reconstruction-oriented planners value observations by their contribution to surfaces, via volumetric information gain~\citep{isler2016information}, trajectory optimization over a prior model~\citep{roberts2017submodular,smith2018aerial}, or surface frontiers~\citep{senarathne2016surface,song2018surface,hardouin2020nbv,zhang2024soar}; EPIC~\citep{geng2024epic} further evaluates surface observation quality in large-scale LiDAR exploration. Learning-based methods predict coverage gain~\citep{guedon2023macarons} or long-horizon trajectory utility~\citep{li2026magician}, and radiance-field methods select views by model uncertainty~\citep{jiang2024fisherrf}. Omnidirectional sensing~\citep{liu2024omninxt} removes heading search, as in position-only exploration with multi-fisheye cameras~\citep{wang2026palm}.

\subsection{Feed-Forward 3D Geometry}

Feed-forward reconstruction replaces iterative SfM/MVS matching with direct geometric prediction~\citep{wang2023dustr,leroy2024mast3r,wang2025vggt,wang2025pi3,wang2026vggtomega}, and MapAnything~\citep{keetha2025mapanything} further accepts optional geometric inputs for metric reconstruction. Geometry-aware attention and relative camera encodings inject camera geometry into multi-view transformers~\citep{miyato2024gta,li2025prope,zhang2026ucpe}; our SRA extends this idea to per-token spherical rays with known poses. Monocular panoramic methods handle spherical distortion via distortion-aware designs, projection fusion, or panoramic transformers~\citep{zioulis2018omnidepth,wang2020bifuse,jiang2021unifuse,shen2022panoformer}, and recent feed-forward models accept wide-field-of-view and equirectangular inputs~\citep{wid3r2026,argus2026,guo2026panovggt}. Streaming and chunk-based models propagate long-sequence context through spatial or pointer memory, persistent states, test-time-trained memory, or chunk alignment~\citep{wang2025spann3r,wang2025cut3r,wu2025point3r,zhuo2025streamvggt,deng2025vggtlong,zhang2026loger,xie2026scal3r}, inferring poses jointly with geometry and carrying context mostly in learned memory.

\setlength{\abovecaptionskip}{3pt}
\setlength{\belowcaptionskip}{0pt}

\section{Method}
\label{sec:method}

\begin{figure}[t]
\centering
\includegraphics[width=\linewidth]{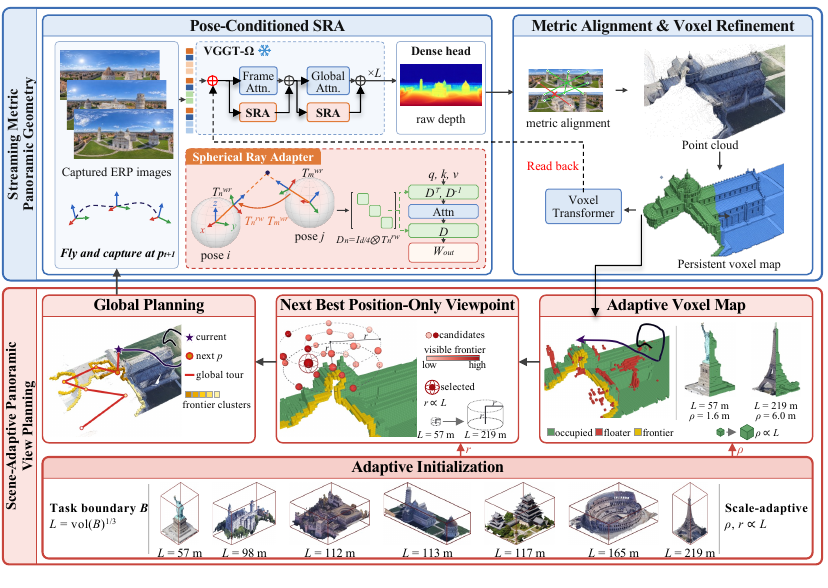}
\vspace{-16pt}
\caption{Overview of FAR. Top: SRA adapts VGGT-$\Omega$ to posed ERP panoramas; the depth is aligned to metric scale and refined in a persistent voxel map. Bottom: with parameters set by Adaptive Initialization, the refined points update a probabilistic map whose structure-anchored frontiers determine the next capture position.}
\label{fig:framework}
\end{figure}

\subsection{Problem Formulation and System Overview}
\label{sec:overview}

\textbf{Problem setup.} A UAV with a $360^\circ\!\times\!180^\circ$ panoramic camera reconstructs an unknown outdoor scene within a task boundary $B\subset\mathbb{R}^3$. The $i$-th capture provides an equirectangular projection (ERP) panorama $I_i$ with a synchronized metric camera-to-world pose $(R_i,c_i)$; a pixel $\mathbf{u}$ with unit ray $r(\mathbf{u})\in\mathbb{S}^2$ and radial depth $d_i(\mathbf{u})$ maps to the world point $X_i(\mathbf{u})=R_i\,r(\mathbf{u})\,d_i(\mathbf{u})+c_i$. As each panorama covers the full sphere, the planner only selects the next capture position $p\in B$, aiming to cover the scene structures in $B$ with minimal flight distance.

\textbf{System overview.} Reconstruction and planning alternate and exchange only metric world points (Figure~\ref{fig:framework}, Algorithm~\ref{alg:far}): for each window $\mathcal{W}$ of consecutive captures, Section~\ref{sec:reconstruction} predicts metric depth, and Section~\ref{sec:planning} updates a probabilistic voxel map and selects the next capture position $p$.

\subsection{Streaming Metric Panoramic Geometry}
\label{sec:reconstruction}

\subsubsection{Pose-Conditioned Spherical Ray Adapter}
\label{sec:sra}

Inspired by the relative ray encoding of UCPE~\citep{zhang2026ucpe}, we insert SRA into a pretrained VGGT-$\Omega$ backbone~\citep{wang2026vggtomega} to obtain a panoramic feed-forward geometry model. SRA addresses the mismatch between features learned under planar perspective projection and the non-linear ERP projection by conditioning attention on the spherical rays and the relative camera poses; for each window $\mathcal{W}$, the network outputs raw radial depth $d_i^{\mathrm{raw}}(\mathbf{u})$ along each ERP ray, which is aligned to metric scale and refined in Section~\ref{sec:metric-alignment}.

Specifically, for token $n$ in frame $i$ with unit ray $r_n=r(\mathbf{u}_n)$ through its patch center $\mathbf{u}_n$, camera rotation $R_i$, center $c_i$, and downward camera axis in the world frame $\mathbf{y}_i=R_i(0,1,0)^\top$, SRA constructs a local ray frame $R_n^{wr}=[\mathbf{x}_n,\mathbf{y}_n,\mathbf{z}_n]$ and a ray-to-world transform $T_n^{wr}$:
\begin{equation}
\begin{aligned}
\mathbf{z}_n &= R_i r_n, \quad
\mathbf{x}_n = \frac{\mathbf{y}_i \times \mathbf{z}_n}{\|\mathbf{y}_i \times \mathbf{z}_n\|}, \quad
\mathbf{y}_n = \mathbf{z}_n \times \mathbf{x}_n, \\
T_n^{wr} &= \begin{bmatrix} R_n^{wr} & c_i - c_{\mathrm{ref}} \\ \mathbf{0}^\top & 1 \end{bmatrix},
\end{aligned}
\label{eq:ray-transform}
\end{equation}
where $c_{\mathrm{ref}}$ is a reference position of the window. Let $T_n^{rw}=(T_n^{wr})^{-1}$. Following UCPE and GTA~\citep{zhang2026ucpe,miyato2024gta}, SRA views the $d$-dimensional query, key, and value features of each attention head as $d/4$ homogeneous 4-vectors and applies the block-diagonal operator $D_n=I_{d/4}\otimes T_n^{rw}$. Keys and values are lifted from their ray frames to a shared frame, and the output is mapped back into the ray frame of the query:
\begin{equation}
o_n=D_n\sum_m \operatorname{softmax}_m\!\left(\frac{(D_n^{\top}q_n)^{\top}D_m^{-1}k_m}{\sqrt d}\right)D_m^{-1}v_m ,
\label{eq:sa-attention}
\end{equation}
where $q_n$, $k_n$, and $v_n$ are linear projections of the feature $h_n$ of token $n$, and $m$ ranges over the tokens attended by $n$. Both the logits and $o_n$ depend on the poses only through the relative transform $T_n^{rw}T_m^{wr}$, and are thus invariant to any rigid change of the world frame. The token update is $h_n\leftarrow h_n+W_{\mathrm{out}}o_n$ with a zero-initialized output projection $W_{\mathrm{out}}$, so SRA initially preserves the behavior of the pretrained backbone and gradually learns a pose-aware panoramic correction.

\subsubsection{Metric Alignment and Persistent Voxel Refinement}
\label{sec:metric-alignment}

SRA produces geometrically structured predictions, but its raw depth still deviates from metric scale. We therefore align it to metric scale before refining it globally. Sparse correspondences obtained by SphereGlue~\citep{gava2023sphereglue} that pass a spherical epipolar check with the known poses (Appendix~\ref{app:reconstruction-details}) are triangulated with the known camera baselines to provide metric depth anchors, and we estimate the scale factor $\sigma_{\mathcal{W}}$ as the exponentiated median of the log-ratios between triangulated and raw depths, giving $d_i^{\mathrm{m}}=\sigma_{\mathcal{W}}\,d_i^{\mathrm{raw}}$ (Eq.~(\ref{eq:scale-align})). Back-projecting this depth along each spherical ray with the known camera pose yields the metric window point cloud $\mathcal{P}_{\mathcal{W}}$.

The window point cloud $\mathcal{P}_{\mathcal{W}}$ and the 2D features $\{G_i\}_{i\in\mathcal{W}}$ are then fused into a persistent global voxel map. Like the voxel backend of AMB3R~\citep{wang2026amb3r}, we discretize metric space with the resolution $\rho$ shared with the planner (Eq.~(\ref{eq:scale-init})), mapping each point $X_i(\mathbf{u})$ to the voxel $v=\lfloor X_i(\mathbf{u})/\rho\rfloor$; unlike AMB3R, which resets its voxel map for each window, our map persists and keeps accumulating voxels over the entire trajectory. The map $\mathcal{M}$ stores, for each voxel, the cumulative feature sum $S_v^{\mathrm{hist}}$ and point count $w_v^{\mathrm{hist}}$, from which the contributions of frames shared with the previous window are removed before accumulation:
\begin{equation}
H_v=\frac{S_v^{\mathrm{hist}}+\sum_{(i,\mathbf{u})\in\mathcal{P}_v^{\mathcal{W}}}G_i[\mathbf{u}]}{w_v^{\mathrm{hist}}+|\mathcal{P}_v^{\mathcal{W}}|},
\label{eq:voxel-acc}
\end{equation}
where $\mathcal{P}_v^{\mathcal{W}}=\{(i,\mathbf{u}) : i\in\mathcal{W},\ \lfloor X_i(\mathbf{u})/\rho\rfloor=v\}$ indexes the current-window points in voxel $v$. A voxel transformer $f_\theta$~\citep{wu2024ptv3} maps the aggregated features $\{H_v\}$ of the active voxels near the current observations to refined voxel features, aggregating structural context in Euclidean neighborhoods; these are interpolated back to the observation points as $\tilde G$ and injected into the frozen 2D backbone, a step we refer to as read-back:
\begin{equation}
h\leftarrow h+\beta\,\operatorname{Conv}_{\mathrm{zero}}(\tilde G),
\label{eq:readback}
\end{equation}
where $\beta$ is a learnable gate. Decoding the updated features yields refined depth and world points, which update $\mathcal{M}$ and are passed directly to the planner. The model is trained in two stages, first SRA and then the voxel refinement (Appendix~\ref{app:training}).

\subsection{Scene-Adaptive Panoramic View Planning}
\label{sec:planning}

Given the metric world points of Section~\ref{sec:reconstruction}, the planner selects the next capture position $p$ among candidates that sufficiently observe structure-anchored frontiers while minimizing flight distance, on a probabilistic voxel map that tolerates noisy predicted geometry and whose metric parameters are initialized from the task scale.

\subsubsection{Adaptive Initialization and Probabilistic Voxel Mapping}
\label{sec:adaptive-init}

Fixed parameters either miss details in small scenes or waste computation in large ones. We therefore take the cube root of the volume of the task boundary $B$ as a characteristic scene length and scale all metric parameters with it:
\begin{equation}
L=\operatorname{vol}(B)^{1/3},\qquad
\rho=\alpha L,\quad r=\gamma L,\quad d_{\mathrm{ret}}=\epsilon L,
\label{eq:scale-init}
\end{equation}
where $\rho$ is the voxel resolution, $r$ the radius of the concentric rings for viewpoint sampling, $d_{\mathrm{ret}}$ the distance for identifying unobservable frontier voxels, and $\alpha$, $\gamma$, and $\epsilon$ dimensionless coefficients. As all lengths scale with $L$ and the map size $L/\rho=\alpha^{-1}$ is independent of the scene size, we use a single set of coefficients for all scenes, from isolated sculptures to large bridges, without the scene-specific metric settings required by conventional frontier planners~\citep{zhou2021fuel,geng2024epic}.

Within $B$, the planner maintains a probabilistic three-state voxel map with occupied, free, and unknown sets $\mathcal{V}_{\mathrm{occ}}$, $\mathcal{V}_{\mathrm{free}}$, and $\mathcal{V}_{\mathrm{unk}}$. At planning step $t$, rays cast from the camera center to the predicted points add $\Delta\ell_t(v)=\Delta_o$ to each end voxel and $-\Delta_f$ to each traversed voxel, accumulated as a clipped log-odds value:
\begin{equation}
\ell_t(v)=\operatorname{clip}\!\left(\ell_{t-1}(v)+\Delta\ell_t(v),\,\ell_{\min},\ell_{\max}\right).
\label{eq:logodds}
\end{equation}
A voxel is occupied if $\ell_t(v)>\tau_o$, free if $\ell_t(v)<-\tau_f$, and unknown otherwise, so later observations can correct an erroneous state caused by a single inaccurate prediction.

\subsubsection{Panoramic View Selection and Convergence}
\label{sec:view-selection}

Classical frontiers~\citep{yamauchi1997frontier}, the boundaries between free and unknown space, often lie in the sky or distant free space outdoors. Following surface-frontier formulations~\citep{song2018surface,zhang2024soar}, we define the structure-anchored frontier as the free voxels that border both unknown and occupied space:
\begin{equation}
\mathcal{F}=\left\{v \in \mathcal{V}_{\mathrm{free}} \,\middle|\,
\mathcal{N}_6(v)\cap\mathcal{V}_{\mathrm{unk}}\neq\emptyset \,\land\,
\mathcal{N}_6(v)\cap\mathcal{V}_{\mathrm{occ}}\neq\emptyset\right\},
\label{eq:frontier}
\end{equation}
where $\mathcal{N}_6(v)$ is the 6-connected neighborhood; unlike~\citet{zhang2024soar}, the two neighbors need not be adjacent. $\mathcal{F}$ is grouped into connected clusters $\{F_j\}$, and a frontier voxel approached within $d_{\mathrm{ret}}$ without being resolved is deemed unobservable and excluded from viewpoint selection.

For each cluster $F_j$, candidate positions are sampled on concentric rings of radius $r$ at multiple heights (Appendix~\ref{app:planning-details}). As the panorama observes all directions, each candidate is scored by position alone, without yaw search, through its visibility score $S(p,F_j)$, the number of voxels of $F_j$ with an unobstructed line of sight from $p$. Among candidates reaching a prescribed score threshold, a global--local route planner adapted from FUEL~\citep{zhou2021fuel} selects the next capture position while minimizing flight distance.

Since occlusions and unreachable surfaces can keep $\mathcal{F}$ nonempty, acquisition stops when the number $N_t=|\mathcal{F}^{\mathrm{a}}|$ of active frontier voxels $\mathcal{F}^{\mathrm{a}}\subseteq\mathcal{F}$, i.e., those not deemed unobservable, falls below a fraction $\eta$ of its peak $N_{\mathrm{peak}}$ so far:
\begin{equation}
N_t<\eta N_{\mathrm{peak}},
\label{eq:peak-ratio}
\end{equation}
a relative criterion that is invariant to the scene scale.

\section{Experiments}
\label{sec:experiments}

We evaluate planning efficiency (Section~\ref{sec:planning-efficiency}) with two controlled comparisons, one of planners under the same ground-truth geometry and one of geometry sources under the same planner, and then assess the geometry itself (Section~\ref{sec:recon-exp}), its downstream use in 3D Gaussian Splatting~\citep{kerbl2023gaussian} (3DGS, Section~\ref{sec:3dgs}), and the reconstruction components (Section~\ref{sec:ablation}).

\begin{table}[t]
\centering
\caption{Planning efficiency on the $11$ Macarons++ scenes, ordered by scene scale $\mathrm{vol}(B)^{1/3}$. In each metric block, the upper group compares planners with ground-truth depth, and the lower group compares geometry sources under the FAR planner. Values are means over five start positions per scene. Bold: best per group. Path length should be read together with coverage.}
\label{tab:planning-efficiency}
\footnotesize
\setlength{\tabcolsep}{2.0pt}
\begin{tabular}{@{}l *{11}{r} @{\hspace{6pt}}r@{}}
\toprule
Method & Red. & Lib. & Pan. & Neu. & Alh. & Pisa & Fus. & Dun. & Col. & Eif. & Bri. & Mean \\
$\mathrm{vol}(B)^{1/3}$ (m) &\textit{45} & \textit{57} & \textit{73} & \textit{98} & \textit{113} & \textit{113} & \textit{117} & \textit{163} & \textit{165} & \textit{219} & \textit{233} & -- \\
\midrule[\heavyrulewidth]
\multicolumn{13}{@{}l}{\textit{Coverage at $\varepsilon=1.0$\,m (\%)}\,$\uparrow$} \\
\hspace{0.5em}EPIC (w/ GT depth) & \textbf{94.1} & 84.4 & \textbf{84.4} & 68.9 & 62.2 & 63.0 & 61.6 & 84.3 & 40.2 & 52.9 & 25.5 & 65.6 \\
\hspace{0.5em}MAGICIAN (w/ GT depth) & 93.5 & 81.7 & 70.8 & 78.2 & 75.3 & 69.4 & 94.2 & 94.0 & 67.2 & 67.7 & 81.2 & 79.4 \\
\hspace{0.5em}FAR (w/ GT depth) & 93.2 & \textbf{85.2} & 82.0 & \textbf{99.0} & \textbf{77.6} & \textbf{71.3} & \textbf{96.4} & \textbf{98.9} & \textbf{71.9} & \textbf{75.6} & \textbf{90.3} & \textbf{85.6} \\
\cmidrule{1-13}
\hspace{0.5em}DAP & 17.7 & 43.1 & 30.6 & 21.2 & 12.5 & 13.1 & 9.9 & 0.2 & 1.0 & 0.8 & 1.4 & 13.8 \\
\hspace{0.5em}PanoVGGT & 58.0 & 94.0 & 69.1 & 73.5 & 79.7 & 73.2 & 72.4 & 77.2 & 65.1 & 32.5 & 66.7 & 69.2 \\
\hspace{0.5em}Ours & \textbf{100.0} & \textbf{99.8} & \textbf{74.2} & \textbf{89.6} & \textbf{82.9} & \textbf{79.4} & \textbf{86.3} & \textbf{86.7} & \textbf{66.7} & \textbf{72.8} & \textbf{77.7} & \textbf{83.3} \\
\midrule[\heavyrulewidth]
\multicolumn{13}{@{}l}{\textit{Coverage--path AUC}\,$\uparrow$} \\
\hspace{0.5em}EPIC (w/ GT depth) & 0.615 & 0.475 & 0.591 & 0.471 & 0.271 & 0.427 & 0.396 & 0.310 & 0.194 & 0.288 & 0.111 & 0.377 \\
\hspace{0.5em}MAGICIAN (w/ GT depth) & 0.486 & 0.574 & 0.500 & 0.494 & 0.486 & 0.467 & 0.589 & 0.539 & 0.422 & 0.393 & 0.554 & 0.500 \\
\hspace{0.5em}FAR (w/ GT depth) & \textbf{0.836} & \textbf{0.708} & \textbf{0.654} & \textbf{0.785} & \textbf{0.596} & \textbf{0.565} & \textbf{0.789} & \textbf{0.738} & \textbf{0.530} & \textbf{0.451} & \textbf{0.638} & \textbf{0.663} \\
\cmidrule{1-13}
\hspace{0.5em}DAP & 0.056 & 0.272 & 0.159 & 0.138 & 0.081 & 0.076 & 0.047 & 0.002 & 0.008 & 0.007 & 0.008 & 0.078 \\
\hspace{0.5em}PanoVGGT & 0.205 & 0.603 & 0.506 & 0.429 & 0.497 & 0.485 & 0.565 & 0.472 & 0.436 & 0.036 & 0.398 & 0.421 \\
\hspace{0.5em}Ours & \textbf{0.802} & \textbf{0.899} & \textbf{0.608} & \textbf{0.683} & \textbf{0.574} & \textbf{0.614} & \textbf{0.651} & \textbf{0.664} & \textbf{0.450} & \textbf{0.521} & \textbf{0.512} & \textbf{0.634} \\
\midrule[\heavyrulewidth]
\multicolumn{13}{@{}l}{\textit{Path length (m)}\,$\downarrow$} \\
\hspace{0.5em}EPIC (w/ GT depth) & 408 & 725 & 1507 & 1046 & 1291 & 2519 & 1444 & 3775 & 2214 & 2398 & 2547 & 1807 \\
\hspace{0.5em}MAGICIAN (w/ GT depth) & 547 & 592 & \textbf{729} & 806 & 1058 & 1254 & 1465 & 1821 & 1985 & 2706 & \textbf{2440} & 1400 \\
\hspace{0.5em}FAR (w/ GT depth) & \textbf{180} & \textbf{368} & 758 & \textbf{685} & \textbf{832} & \textbf{1006} & \textbf{903} & \textbf{1278} & \textbf{1493} & \textbf{1887} & 2836 & \textbf{1111} \\
\cmidrule{1-13}
\hspace{0.5em}DAP & 2957 & 2392 & 1719 & 2164 & 1399 & 1576 & 1412 & 2384 & 2405 & \textbf{400} & 6864 & 2334 \\
\hspace{0.5em}PanoVGGT & \textbf{124} & \textbf{411} & 605 & \textbf{579} & 837 & \textbf{743} & \textbf{528} & 1538 & \textbf{1137} & 913 & \textbf{1632} & \textbf{822} \\
\hspace{0.5em}Ours & 433 & 434 & \textbf{456} & 698 & \textbf{829} & 1086 & 621 & \textbf{1413} & 1622 & 1632 & 1961 & 1017 \\
\bottomrule
\end{tabular}
\end{table}

\subsection{Experimental Setup}
\label{sec:exp-setup}

\begin{figure}[t]
\centering
\includegraphics[width=\linewidth]{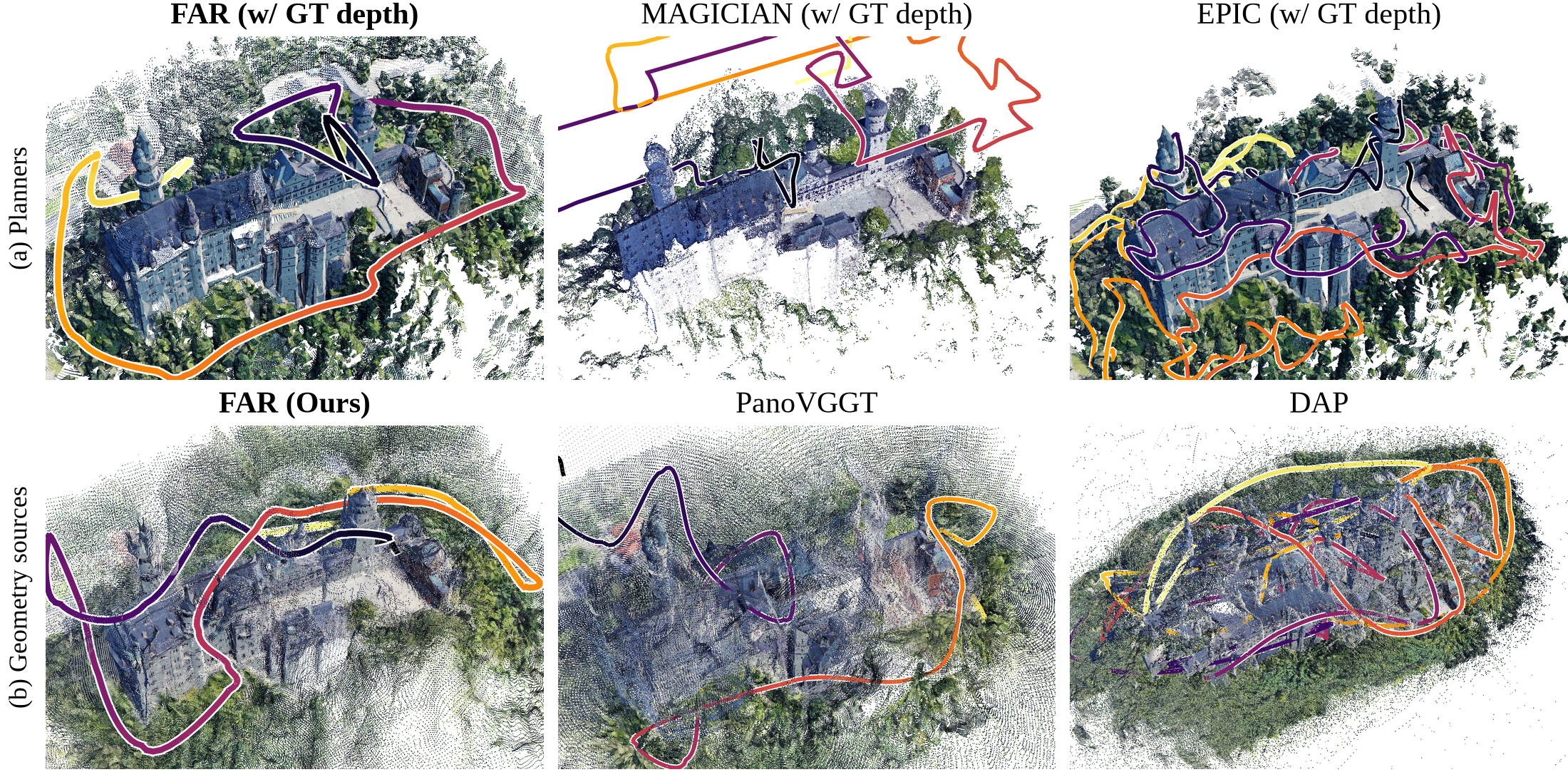}
\caption{Trajectories on Neuschwanstein, showing the highest-coverage run of each method. (a) Planners with ground-truth depth. (b) The FAR planner driven by each geometry source, rendered with the point clouds from predicted depth. Color encodes flight progress.}
\label{fig:e1-traj}
\end{figure}

\begin{figure}[t]
\centering
\begin{minipage}[t]{0.495\linewidth}
\centering
\includegraphics[width=\linewidth]{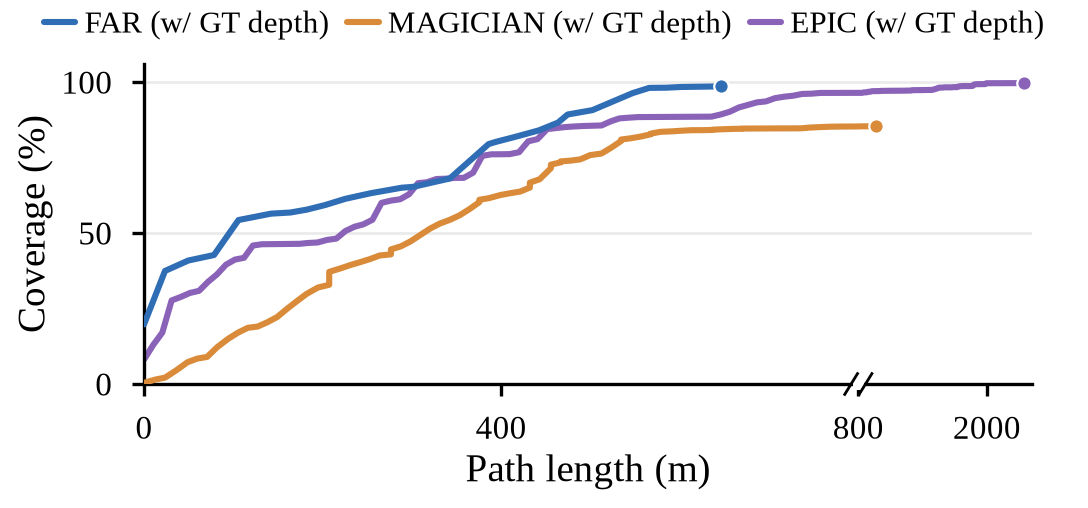}\\
{\small (a) Planners with ground-truth depth}
\end{minipage}\hfill
\begin{minipage}[t]{0.495\linewidth}
\centering
\includegraphics[width=\linewidth]{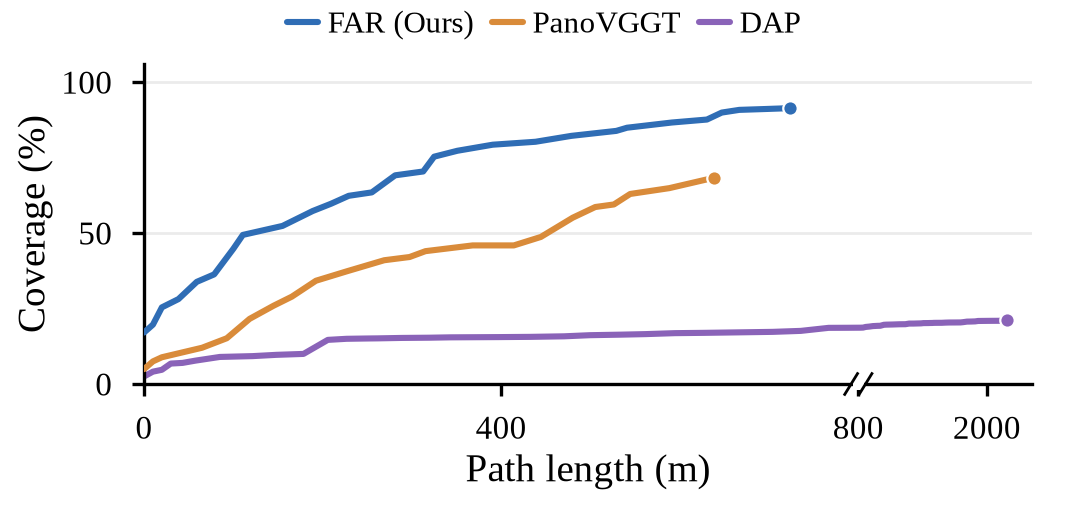}\\
{\small (b) Geometry sources under the FAR planner}
\end{minipage}
\caption{Coverage ($\varepsilon=1.0$\,m) versus path length on Neuschwanstein for the runs in Figure~\ref{fig:e1-traj}. Path-length axes are compressed beyond the break marks.}
\label{fig:e1-curves}
\end{figure}

\textbf{Simulation platform and benchmark.} Our platform renders panoramic UAV observations, as in AirSim360~\citep{ge2025airsim360}, and provides real-time interfaces for external planners and perception modules, supporting both closed-loop and open-loop evaluation. On this platform, we build FAR26, $20$ high-fidelity Unreal Engine outdoor scenes with panoramic observations, accurate poses, and ground-truth geometry (Appendix~\ref{app:far26}).

\textbf{Datasets.} Planning is evaluated on the $11$ Macarons++ outdoor scenes~\citep{guedon2023macarons,li2026magician}, real-scan landmark meshes with $\mathrm{vol}(B)^{1/3}$ from $45$\,m to $233$\,m, and reconstruction also on the FAR26 test scenes, using posed panoramas from FAR flights with ground-truth depth.

\textbf{Baselines.} The first planning comparison feeds the same ground-truth depth to EPIC~\citep{geng2024epic} (LiDAR), MAGICIAN~\citep{li2026magician} (perspective camera), and FAR (ERP panorama) through their native sensors; the second drives the FAR planner with depth from DAP~\citep{lin2026dap}, PanoVGGT~\citep{guo2026panovggt}, or our model. Reconstruction baselines are VGGT-$\Omega$~\citep{wang2026vggtomega}, Argus~\citep{argus2026}, Wid3R~\citep{wid3r2026}, and PanoVGGT, all aligned to metric scale with our pose-based triangulation (Section~\ref{sec:metric-alignment}), while monocular DAP is used as is. Planning results \ql{in Table~\ref{tab:planning-efficiency}} are averaged over five start positions per scene (details in Appendix~\ref{app:exp-details}).

\textbf{Metrics.} For planning, following MACARONS~\citep{guedon2023macarons} and MAGICIAN~\citep{li2026magician}, coverage is the fraction of $10^{5}$ ground-truth surface points within $\varepsilon=1.0$\,m of the point cloud from the depth consumed by the planner, and path length is the total flight distance, both at the end of a run; AUC is the normalized area under the coverage--path curve up to a per-scene budget, the shortest mean path of the planners with ground-truth depth, so a higher AUC means faster coverage per meter. For reconstruction, depth is evaluated with AbsRel, RMSE, and $\delta_{1.25}$, fused point clouds with Rel, Acc, Comp, and $F$@1m, and 3DGS renders with PSNR, SSIM, and LPIPS.

\subsection{Planning Efficiency}
\label{sec:planning-efficiency}

\textbf{Planners on ground-truth geometry.} Under identical ground-truth depth (Table~\ref{tab:planning-efficiency}, top), FAR achieves the highest mean coverage ($85.6\%$ vs.\ $79.4\%$ for MAGICIAN and $65.6\%$ for EPIC), the highest AUC on all $11$ scenes (mean $0.663$ vs.\ $0.500$ and $0.377$), and a $20.6\%$ and $38.5\%$ shorter mean path. Circling the structures in a few loops (Figure~\ref{fig:e1-traj}(a)), it gains coverage fastest (Figure~\ref{fig:e1-curves}(a)).

\textbf{Geometry sources under the FAR planner.} With our model, FAR retains $97\%$ and $96\%$ of its coverage and AUC with ground-truth depth ($83.3\%$, $0.634$) and outperforms PanoVGGT and DAP in both metrics on every scene. On Red., Lib., Alh., and Pisa, its coverage even exceeds that with ground-truth depth, which we attribute to the noise and extra points of predicted depth promoting further exploration. PanoVGGT flies shorter but ends lower (Figure~\ref{fig:e1-curves}(b)), and DAP covers little (Figure~\ref{fig:e1-traj}(b)).

\ql{\textbf{Same sensor configuration.} To separate planner performance from sensing, we also evaluate all three planners with an omnidirectional field of view, a $50$\,m range, and ground-truth depth, averaging over multiple start positions per scene (Table~\ref{tab:same-sensor}). FAR exceeds MAGICIAN and EPIC in coverage by $4.7$ and $17.8$ percentage points, respectively, while flying approximately $12\%$ and $11\%$ less. Its coverage and path advantages therefore remain with the sensor fixed.}

\begin{figure}[t]
\centering
\includegraphics[width=\linewidth]{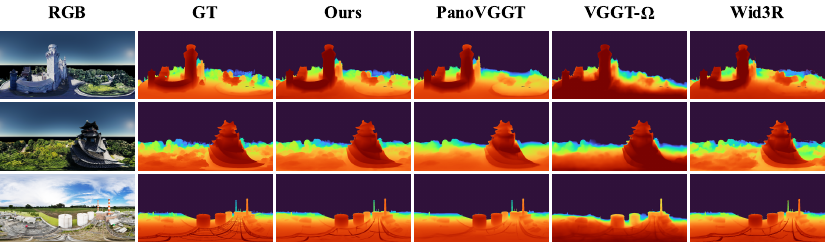}
\caption{Qualitative multi-view metric depth on Neuschwanstein, Fushimi, and a factory scene (top to bottom). Baseline predictions are scale-aligned as in Table~\ref{tab:geometry}. Color is stretched over non-sky depth, and sky takes the darkest color.}
\label{fig:pano-depth}
\end{figure}

\begin{table}[t]
  \centering
  \caption{\ql{Planning with native and identical sensors on Macarons++. Native results are from Table~\ref{tab:planning-efficiency}; the added comparison uses an omnidirectional $50$\,m sensor for every planner. All rows use ground-truth depth. Coverage uses $\varepsilon=1.0$\,m. Best results within each configuration are in \textbf{bold}.}}
  \label{tab:same-sensor}
  \footnotesize
  \setlength{\tabcolsep}{5pt}
  \begin{tabular}{llrrr}
    \toprule
    Sensor & Method & Coverage (\%)$\uparrow$ & Path (m)$\downarrow$ & AUC$\uparrow$ \\
    \midrule
    \multirow{3}{*}{Native} & EPIC & 65.6 & 1807 & 0.377 \\
    & MAGICIAN & 79.4 & 1400 & 0.500 \\
    & FAR & \textbf{85.6} & \textbf{1111} & \textbf{0.663} \\
    \midrule
    \multirow{3}{*}{Omnidirectional, 50\,m} & EPIC & 67.4 & 1756 & 0.437 \\
    & MAGICIAN & 80.5 & 1795 & 0.604 \\
    & FAR & \textbf{85.2} & \textbf{1571} & \textbf{0.623} \\
    \bottomrule
  \end{tabular}
\end{table}

\begin{figure}[t]
\centering
\includegraphics[width=0.75\linewidth]{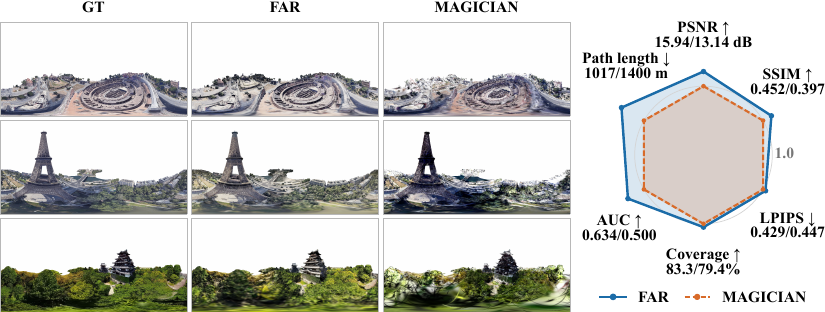}
\caption{Novel-view synthesis. Left: ground-truth, FAR, and MAGICIAN renders. Right: FAR (predicted depth) vs.\ MAGICIAN (ground-truth depth) on rendering and planning metrics (Table~\ref{tab:planning-efficiency}), averaged over the 11 Macarons++ scenes and normalized by MAGICIAN.}
\label{fig:nvs-radar}
\end{figure}

\begin{table}[t]
  \centering
  \caption{Multi-view metric depth (per 8-frame window) and 3D reconstruction (fused over the trajectory) on Macarons++ and the FAR26 test scenes. Baselines are aligned to metric scale as ours. RMSE, Acc, and Comp are in meters; Rel is the relative error and $F$@1m the F-score at 1\,m. Best results are in \textbf{bold}.}
  \label{tab:geometry}
  \footnotesize
  \setlength{\tabcolsep}{3pt}
  \begin{tabular}{lccccccc}
    \toprule
    & \multicolumn{3}{c}{Depth estimation} & \multicolumn{4}{c}{3D reconstruction} \\
    \cmidrule(lr){2-4}\cmidrule(lr){5-8}
    Method
      & AbsRel$\downarrow$ & RMSE$\downarrow$ & $\delta_{1.25}\uparrow$
      & Rel\%$\downarrow$ & Acc$\downarrow$ & Comp$\downarrow$ & $F$@1m$\uparrow$ \\
    \midrule
    \multicolumn{8}{@{}l}{\textit{Macarons++}} \\
    VGGT-$\Omega$~\citep{wang2026vggtomega} & 0.3047 & 38.29 & 0.4343 & 31.14 & 0.928 & 0.622 & 0.292 \\
    Argus~\citep{argus2026}         & 0.5328 & 69.61 & 0.2481 & 60.35 & 0.974 & 0.731 & 0.227 \\
    Wid3R~\citep{wid3r2026}         & 0.1553 & 40.95 & 0.7829 & 14.95 & 0.900 & 0.522 & 0.458 \\
    PanoVGGT~\citep{guo2026panovggt}      & 0.1667 & 27.18 & 0.7684 & 17.10 & 0.850 & 0.493 & 0.499 \\
    \textbf{Ours} & \textbf{0.1196} & \textbf{23.29} & \textbf{0.8647} & \textbf{11.25} & \textbf{0.780} & \textbf{0.462} & \textbf{0.586} \\
    \midrule
    \multicolumn{8}{@{}l}{\textit{FAR26}} \\
    VGGT-$\Omega$~\citep{wang2026vggtomega} & 0.2908 & 36.16 & 0.5226 & 30.37 & 0.875 & 0.474 & 0.349 \\
    Argus~\citep{argus2026}         & 0.2864 & 38.17 & 0.4022 & 28.75 & 0.894 & 0.485 & 0.373 \\
    Wid3R~\citep{wid3r2026}         & 0.1069 & 19.92 & 0.8967 & 9.80  & 0.812 & 0.344 & 0.583 \\
    PanoVGGT~\citep{guo2026panovggt}      & 0.1294 & 15.18 & 0.8475 & 13.14 & 0.779 & 0.358 & 0.587 \\
    \textbf{Ours} & \textbf{0.0696} & \textbf{12.09} & \textbf{0.9450} & \textbf{6.55} & \textbf{0.667} & \textbf{0.301} & \textbf{0.740} \\
    \bottomrule
  \end{tabular}
\end{table}

\subsection{3D Reconstruction}
\label{sec:recon-exp}

We evaluate this geometry per 8-frame window with depth metrics and fused over the full trajectory with surface metrics. Our model achieves the best result in every metric on both datasets (Table~\ref{tab:geometry}); relative to the best baseline in each metric, it lowers AbsRel by $23.0\%$ and $34.9\%$ and Rel by $24.7\%$ and $33.2\%$, and raises $F$@1m by $17.4\%$ and $26.1\%$ on Macarons++ and FAR26, respectively. Its depth also better preserves the boundaries of the towers, the tiered roof, and the chimneys (Figure~\ref{fig:pano-depth}).

\ql{An additional comparison with MapAnything, which accepts camera intrinsics and metric poses, is provided in Appendix~\ref{app:mapanything}.}

\subsection{3D Gaussian Splatting}
\label{sec:3dgs}

The fused point cloud of the shorter, RGB-only FAR flight (Section~\ref{sec:planning-efficiency}) initializes a 3DGS scene, compared with MAGICIAN using ground-truth depth. \ql{The original comparison uses FastGS~\citep{ren2026fastgs} for MAGICIAN and SPaGS~\citep{li2025spags} for FAR, without access to test cameras, and scores both at the same ten panoramas (Appendix~\ref{app:exp-details}). FAR reaches 15.94\,dB PSNR, 0.452 SSIM, and 0.429 LPIPS, against 13.14\,dB, 0.397, and 0.447 for MAGICIAN (Figure~\ref{fig:nvs-radar}).}

\ql{\textbf{Common 3DGS pipeline.} To control for the splatting method, we also train FAR observations with FastGS using the same configuration as the released MAGICIAN model (Table~\ref{tab:common-3dgs}). Each $1024\times512$ FAR panorama is resampled into six $90^\circ$, $256\times256$ cubemap faces with a shared camera center and corresponding known poses. Both models are evaluated with the same SPaGS ERP renderer at ten test positions per scene, independent of either flight. With FastGS fixed, FAR improves PSNR by $2.15$\,dB and SSIM by $0.037$, and reduces LPIPS by $0.004$, while flying $27\%$ less ($1017$ vs.\ $1400$\,m).}

\begin{figure}[t]
\centering
\includegraphics[width=\linewidth]{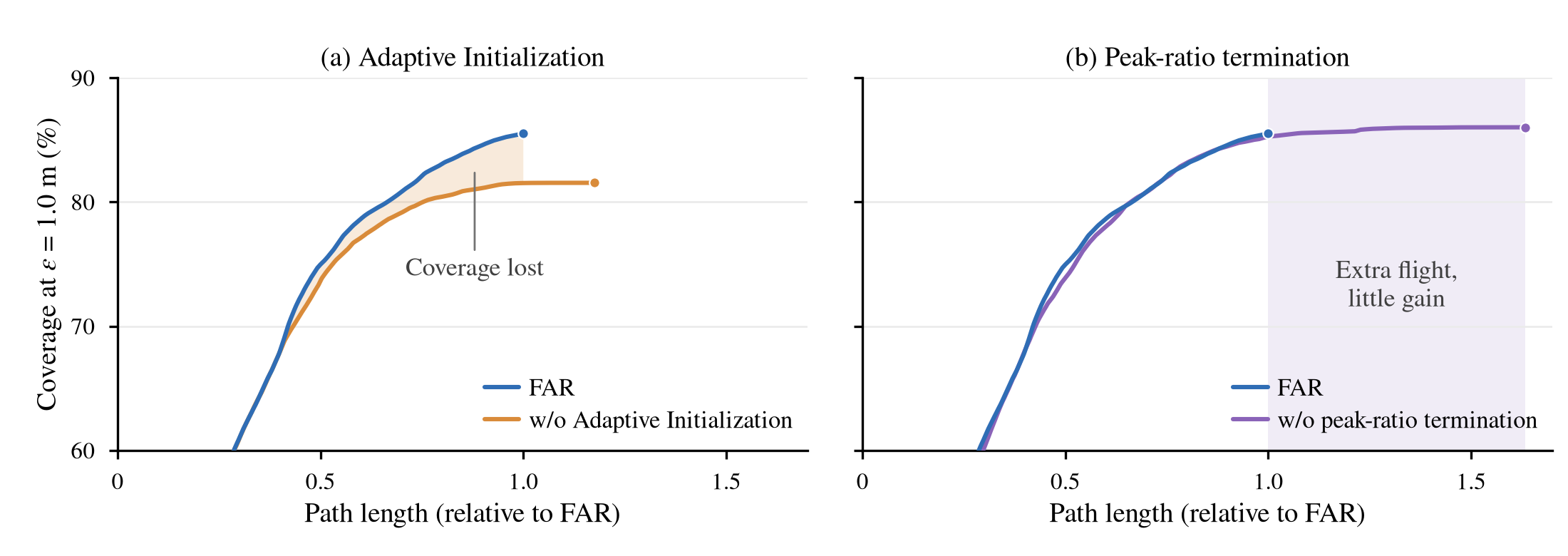}
\caption{\ql{Planning ablations with ground-truth depth on Macarons++ ($\varepsilon=1.0$\,m). Path length is relative to FAR.}}
\label{fig:abl-cov-path}
\end{figure}

\begin{table}[t]
  \centering
  \caption{\ql{3DGS rendering quality on Macarons++. The two FastGS rows compare acquisition with the training method fixed; the original FAR/SPaGS result is included for reference. All models use the same ERP rendering and test positions.}}
  \label{tab:common-3dgs}
  \footnotesize
  \setlength{\tabcolsep}{4pt}
  \begin{tabular}{lllrrr}
    \toprule
    Method & Training & Initial geometry & PSNR$\uparrow$ & SSIM$\uparrow$ & LPIPS$\downarrow$ \\
    \midrule
    MAGICIAN & FastGS & GT depth & 13.14 & 0.397 & 0.447 \\
    FAR (original) & SPaGS & Predicted depth & 15.94 & 0.452 & 0.429 \\
    FAR (FastGS) & FastGS & Predicted depth & 15.29 & 0.434 & 0.443 \\
    \bottomrule
  \end{tabular}
\end{table}

\begin{table}[t]
  \centering
  \caption{Ablation on Macarons++ with the metrics of Table~\ref{tab:geometry}. Best results are in \textbf{bold}.}
  \label{tab:ablation}
  \footnotesize
  \setlength{\tabcolsep}{3pt}
  \begin{tabular}{lccccccc}
    \toprule
    & \multicolumn{3}{c}{Depth estimation} & \multicolumn{4}{c}{3D reconstruction} \\
    \cmidrule(lr){2-4}\cmidrule(lr){5-8}
    Setting
      & AbsRel$\downarrow$ & RMSE$\downarrow$ & $\delta_{1.25}\uparrow$
      & Rel\%$\downarrow$ & Acc$\downarrow$ & Comp$\downarrow$ & $F$@1m$\uparrow$ \\
    \midrule
    w/o SRA & 0.1914 & 31.46 & 0.6821 & 19.37 & 0.872 & 0.561 & 0.433 \\
    w/o alignment & 0.2073 & 37.72 & 0.5872 & 18.06 & 0.930 & 0.693 & 0.370 \\
    w/o refinement & 0.1337 & 26.54 & 0.8240 & 12.16 & 0.811 & 0.498 & 0.545 \\
    \midrule
    \textbf{Ours} & \textbf{0.1196} & \textbf{23.29} & \textbf{0.8647} & \textbf{11.25} & \textbf{0.780} & \textbf{0.462} & \textbf{0.586} \\
    \bottomrule
  \end{tabular}
\end{table}

\subsection{Ablation Study}
\label{sec:ablation}

We ablate the three components of Section~\ref{sec:reconstruction} on Macarons++ (Table~\ref{tab:ablation}): \textbf{w/o SRA} fine-tunes only the depth head of the frozen VGGT-$\Omega$, \textbf{w/o alignment} fuses the raw depth $d^{\mathrm{raw}}$ without Eq.~(\ref{eq:scale-align}), and \textbf{w/o refinement} skips the voxel refinement and read-back of Eq.~(\ref{eq:readback}). Removing any component degrades all seven metrics. Without SRA, Rel is the highest ($19.37\%$), suggesting that the depth head alone cannot adapt perspective features to the ERP projection; without alignment, windows are fused at inconsistent scales, giving the largest errors in six of the seven metrics (AbsRel $+73.3\%$, Comp $+50.0\%$); without refinement, the drops are smaller but consistent ($F$@1m $0.586\rightarrow0.545$).

\ql{Figure~\ref{fig:abl-cov-path} shows that removing Adaptive Initialization reduces coverage, while disabling peak-ratio termination extends flight with little coverage gain.}

\FloatBarrier
\section{Conclusion}
\label{sec:conclusion}
We presented FAR, a closed-loop perception--planning--capture framework that exploits panoramic vision for fast active reconstruction. As each panorama observes the full sphere, FAR reduces view planning to selecting capture positions. SRA adapts a perspective feed-forward backbone to posed ERP panoramas, whose depth is aligned to metric scale and refined in a persistent voxel map; Adaptive Initialization derives all metric planning parameters from the task scale, so that a single set of coefficients serves scenes from $45$\,m to $233$\,m. FAR achieves higher coverage per meter flown than existing planners and more accurate metric geometry than existing feed-forward models.

\textbf{Limitations.} Like most active reconstruction systems, FAR assumes accurate synchronized poses, whereas GNSS and visual--inertial estimates drift in large outdoor scenes; refining poses jointly with geometry online remains open. Sky, water, glass, and thin structures remain challenging for feed-forward depth prediction, and dynamic objects violate the static-scene assumption shared by current methods. Real-flight deployment under onboard compute limits is left for future work.

\section*{Reproducibility Statement}
Section~\ref{sec:method} and Algorithm~\ref{alg:far} (Appendix~\ref{app:algorithm}) describe the complete closed-loop pipeline. Implementation details of the reconstruction model are given in Appendix~\ref{app:reconstruction-details}, its training data, scene split, objectives, and loss weights in Appendix~\ref{app:training}, and the planning details in Appendix~\ref{app:planning-details}. Appendix~\ref{app:far26} describes the simulation platform and the FAR26 benchmark, and Appendix~\ref{app:exp-details} lists the sensor settings and metric definitions. \ql{The MapAnything comparison is provided in Appendix~\ref{app:mapanything}.} The simulator, benchmark, and models are released at \url{https://github.com/Insta360-Research-Team/FAR}.

\section*{AI Use Statement}
\ql{Generative AI (ChatGPT and Claude) assisted manuscript polishing, figure and table formatting, and content consistency checks. The central ``Omnidirectional View'' illustration in Figure~\ref{fig:teaser} combines a 3D scene generated with OpenAI's ChatGPT Image based on one of our existing scenes, a photograph of our UAV, and a panoramic sphere composed from visual materials in PowerPoint. It illustrates omnidirectional acquisition. All other result images were produced by our experiments.} All AI-assisted content was reviewed by the authors, who take full responsibility for the final content of this work.

\FloatBarrier
\bibliography{iclr2027_conference}
\bibliographystyle{iclr2027_conference}

\newpage
\appendix

\section{APPENDIX}
\label{app:overview}

This appendix complements Sections~\ref{sec:method} and~\ref{sec:experiments} with the following details:
\begin{itemize}
    \item the complete closed-loop procedure of FAR in Appendix~\ref{app:algorithm};
    \item reconstruction implementation details, including the SRA update, metric scale estimation, and persistent voxel refinement, in Appendix~\ref{app:reconstruction-details};
    \item the training data and two-stage training objectives in Appendix~\ref{app:training};
    \item planning implementation details, including scale adaptation, probabilistic mapping, frontier clustering, routing, and execution, in Appendix~\ref{app:planning-details};
    \item the simulation platform and the scenes of the FAR26 benchmark in Appendix~\ref{app:far26};
    \item experimental details, including sensor settings, metrics, and additional planning analysis, in Appendix~\ref{app:exp-details}.
\end{itemize}

\subsection{Closed-Loop Algorithm}
\label{app:algorithm}

Algorithm~\ref{alg:far} summarizes the perception--planning--capture loop of Section~\ref{sec:overview}. Reconstruction and planning exchange only metric world points; the scale-dependent planning parameters are computed once from the task boundary before the flight.

\begin{algorithm}[H]
  \caption{Fast Active Reconstruction (FAR)}
  \label{alg:far}
  \begin{algorithmic}[1]
    \Require Task boundary $B$, initial capture position $p_0\in B$, termination ratio $\eta$
    \Ensure Captured panoramas with poses $\mathcal{C}$ and fused metric world geometry
    \State Compute $L$, $\rho$, $r$, and $d_{\mathrm{ret}}$ from $B$ \Comment{Eq.~(\ref{eq:scale-init})}
    \State Initialize voxel map $\mathcal{M}\gets\emptyset$, log-odds map $\ell_0\equiv 0$, $\mathcal{C}\gets\emptyset$, $N_{\mathrm{peak}}\gets 0$, $t\gets 0$
    \Loop
      \State Capture $I_t$ with pose $(R_t,c_t)$ at $p_t$ and append it to $\mathcal{C}$
      \State Form the window $\mathcal{W}_t$ from the latest captures
      \State Predict raw radial depth $d^{\mathrm{raw}}$ with SRA \Comment{Section~\ref{sec:sra}}
      \State Align $d^{\mathrm{raw}}$ to metric depth $d^{\mathrm{m}}$ and back-project to $\mathcal{P}_{\mathcal{W}_t}$ \Comment{Eq.~(\ref{eq:scale-align})}
      \State Fuse $\mathcal{P}_{\mathcal{W}_t}$ into $\mathcal{M}$ and decode refined world points \Comment{Eqs.~(\ref{eq:voxel-acc}),~(\ref{eq:readback})}
      \State Update $\ell_t$ by spherical ray casting and extract $\mathcal{F}$ and $\{F_j\}$ \Comment{Eqs.~(\ref{eq:logodds}),~(\ref{eq:frontier})}
      \State Exclude frontier voxels approached within $d_{\mathrm{ret}}$ but not resolved
      \State $N_t\gets|\mathcal{F}^{\mathrm{a}}|$, \ $N_{\mathrm{peak}}\gets\max(N_{\mathrm{peak}},N_t)$
      \If{$N_t<\eta N_{\mathrm{peak}}$} \Comment{Eq.~(\ref{eq:peak-ratio})}
        \State \textbf{break}
      \EndIf
      \State Generate ring candidates of radius $r$ and filter them by $S(p,F_j)$ \Comment{Section~\ref{sec:view-selection}}
      \If{no frontier cluster has a valid reachable candidate}
        \State \textbf{break}
      \EndIf
      \State Select $p_{t+1}$ by global--local routing and fly along a collision-free path
      \State $t\gets t+1$
    \EndLoop
    \State \Return $\mathcal{C}$ and the fused metric world geometry
  \end{algorithmic}
\end{algorithm}

\subsection{Reconstruction Implementation Details}
\label{app:reconstruction-details}

\textbf{Spherical Ray Adapter.} SRA is inserted into each transformer block of VGGT-$\Omega$. Queries, keys, and values are projected to a compressed attention space with one eighth of the backbone width and two heads; camera and register tokens, which lie on no ray, bypass SRA. Subtracting $c_{\mathrm{ref}}$ in Eq.~(\ref{eq:ray-transform}) only keeps the translations small and does not affect the relativity, since $T_n^{rw}T_m^{wr}$ is unchanged when all camera centers are shifted. Eq.~(\ref{eq:sa-attention}) writes only the SRA branch, which operates as a residual alongside the frozen attention of the backbone. The complete token update in each block is therefore
\begin{equation}
h_n\leftarrow h_n+\operatorname{Attn}_{\mathrm{bb}}(h_n)+W_{\mathrm{out}}\,o_n,
\label{eq:sa-residual}
\end{equation}
where $\operatorname{Attn}_{\mathrm{bb}}$ denotes the pretrained backbone attention and $W_{\mathrm{out}}$ is initialized to zero.

\textbf{Metric scale estimation.} Each sparse correspondence $(\mathbf{u}_i,\mathbf{u}_j)$ between frames $i$ and $j$ obtained by SphereGlue~\citep{gava2023sphereglue} is verified against the spherical epipolar constraint
\begin{equation}
\lvert (R_j\, r(\mathbf{u}_j))^\top \hat{\mathbf{n}}_{ij} \rvert < \sin\theta_{\mathrm{epi}},
\label{eq:sphere-epipolar}
\end{equation}
where $\hat{\mathbf{n}}_{ij}$ is the unit normal of $R_i\, r(\mathbf{u}_i)\times(c_j-c_i)$ and $\theta_{\mathrm{epi}}$ is an angular tolerance. For each verified correspondence $k$, triangulating the world rays $R_i\, r(\mathbf{u}_i)$ and $R_j\, r(\mathbf{u}_j)$ from the camera centers $c_i$ and $c_j$ yields a metric depth $z_k^{\mathrm{tri}}$ along the ray of frame $i$. Over the set $\mathcal{A}$ of verified correspondences in window $\mathcal{W}$, the scale factor is
\begin{equation}
\sigma_{\mathcal{W}}=\exp\!\Big(\operatorname{median}_{k\in\mathcal{A}}\big(\log z_k^{\mathrm{tri}}-\log d^{\mathrm{raw}}_{i}(\mathbf{u}_i)\big)\Big),\qquad
d_i^{\mathrm{m}}=\sigma_{\mathcal{W}}\,d_i^{\mathrm{raw}},
\label{eq:scale-align}
\end{equation}
where $d^{\mathrm{raw}}_{i}(\mathbf{u}_i)$ is the raw depth at the matched pixel of correspondence $k$. The median in log space is robust to residual outlier matches, and the alignment introduces no learnable parameters.

\textbf{Persistent voxel refinement.} The voxel transformer $f_\theta$ is implemented with Point Transformer V3~\citep{wu2024ptv3}, which serializes the active voxels along a Hilbert curve so that each attention window remains local in metric space. Refined voxel features are interpolated to the observation points from their $K=16$ nearest voxels to form $\tilde G$. $\operatorname{Conv}_{\mathrm{zero}}$ in Eq.~(\ref{eq:readback}) consists of two $1\times1$ convolutions separated by a GELU, with the second convolution initialized to zero, and the gate $\beta$ of Eq.~(\ref{eq:readback}) is initialized to one. The read-back residual is added at the patch embedding and before each intra-frame and cross-frame attention block. The voxel map $\mathcal{M}$ resides in host memory, and only the active neighborhood of the current window is transferred to the GPU.

\subsection{Training Data and Objectives}
\label{app:training}

\textbf{Training data.} The $20$ FAR26 scenes are split into training and test scenes at a ratio of $4{:}1$, giving $16$ training and $4$ test scenes; all FAR26 results are reported on the test scenes. The reconstruction model is trained on the FAR26 training scenes together with the open-source Holo360D dataset~\citep{ou2026holo360d}, which provides real-world $360^\circ$ images with aligned camera poses and depth maps.

\textbf{Objectives.} Both training stages supervise metric radial depth. Stage~1 freezes the VGGT-$\Omega$ backbone and trains SRA and the dense depth head with
\begin{equation}
\mathcal{L}_1=\mathcal{L}_{\log}+\lambda_{\nabla}\mathcal{L}_{\nabla}+\lambda_{m}\mathcal{L}_{m},
\label{eq:loss-stage1}
\end{equation}
where $\mathcal{L}_{\log}$ is the log-depth residual, $\mathcal{L}_{\nabla}$ is the edge-aware gradient penalty, and $\mathcal{L}_{m}$ is the metric residual. Stage~2 freezes all Stage~1 parameters, trains $f_\theta$ and $\operatorname{Conv}_{\mathrm{zero}}$ on the post-read-back predictions, and adds a surface-normal term $\mathcal{L}_{n}$ that penalizes angular normal deviations:
\begin{equation}
\mathcal{L}_2=\mathcal{L}_1+\lambda_{n}\mathcal{L}_{n}.
\label{eq:loss-stage2}
\end{equation}
Owing to zero initialization, Stage~2 initially reproduces the Stage~1 predictions. We use $\lambda_{\nabla}=1.0$, $\lambda_{m}=0.05$, and $\lambda_{n}=0.1$. Each training sequence starts from an empty voxel map, whereas at inference the map accumulates over the entire flight.

\subsection{Planning Implementation Details}
\label{app:planning-details}

\textbf{Scale adaptation and probabilistic mapping.} The parameterization of Eq.~(\ref{eq:scale-init}) is scale-equivariant: when a scene is uniformly enlarged, $\rho$, $r$, and $d_{\mathrm{ret}}$ grow by the same factor. In the probabilistic map, voxels not traversed by any ray receive no update, and never-observed voxels, with $\ell_t(v)=0$, are unknown. The ratio $\eta$ of Eq.~(\ref{eq:peak-ratio}) controls the trade-off between flight distance and residual coverage.

\textbf{Frontier clustering.} Frontier voxels of Eq.~(\ref{eq:frontier}) are grouped by 26-connectivity, and oversized clusters are recursively split along their principal direction, following FUEL~\citep{zhou2021fuel}.

\textbf{Candidate generation and routing.} For each cluster $F_j$, candidates are sampled on concentric rings of radius $r$ (Eq.~(\ref{eq:scale-init})) around the cluster center at multiple heights and retained only when they lie in known free space, satisfy the task-boundary and safety-distance constraints, and reach the visibility threshold of Section~\ref{sec:view-selection}. The global layer orders the frontier clusters, and the local layer selects one retained candidate per cluster to minimize the resulting flight distance.

\textbf{Execution and termination.} The UAV follows a direct segment when it remains in known free space and respects the maximum step length; otherwise, a 26-connected A* search is performed on the voxel map, where unknown voxels are non-traversable and occupied voxels are inflated by the safety distance. Intermediate nodes are issued as waypoints, and each waypoint triggers a panoramic capture that is integrated in the same way as the capture at $p_{t+1}$. Acquisition terminates when Eq.~(\ref{eq:peak-ratio}) is satisfied or when no frontier cluster has a valid reachable candidate.

\subsection{Simulation Platform and FAR26 Benchmark}
\label{app:far26}

\textbf{Platform.} A standardized planner interface lets external planners, such as EPIC, drive the simulated UAV along their planned paths in real time without modification, and a perception interface streams point clouds to reconstruction modules in real time. The platform thus supports closed-loop evaluation, in which perception, planning, and capture interact online (Section~\ref{sec:planning-efficiency}), and open-loop evaluation of perception modules on recorded flights (Section~\ref{sec:recon-exp}). Ground-truth geometry is obtained for any scene by densely sampling the engine-exported mesh.

\textbf{FAR26.} The $20$ scenes range in scale $\mathrm{vol}(B)^{1/3}$ from $113$\,m to $562$\,m and include city districts, parks, industrial areas, and residential neighborhoods; each is provided with a calibrated task boundary and start frame. The scenes are split into $16$ training and $4$ test scenes (Appendix~\ref{app:training}).

\begin{figure}[t]
  \centering
    \includegraphics[width=0.326\linewidth]{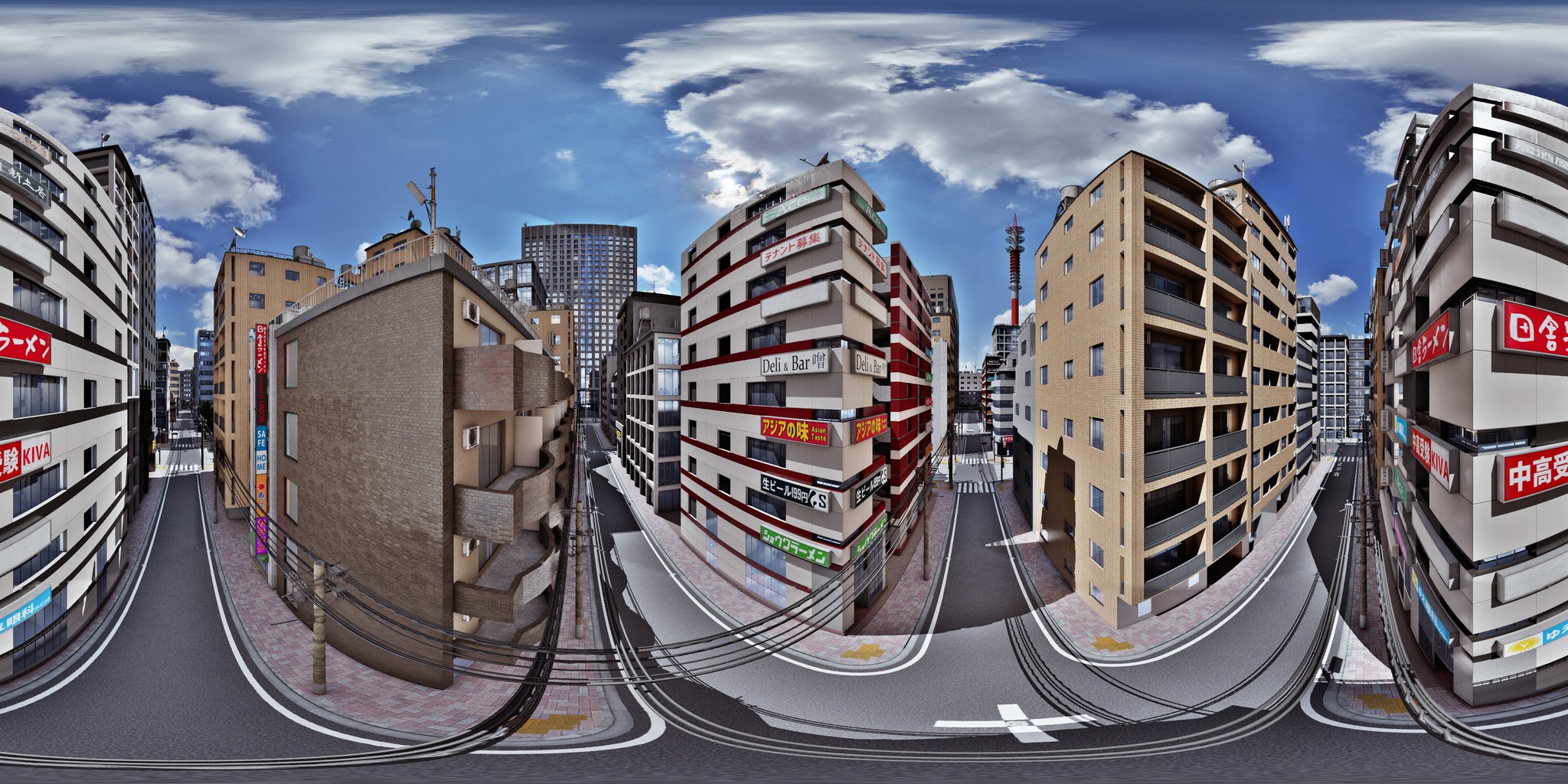}\hspace{0.01\linewidth}\includegraphics[width=0.326\linewidth]{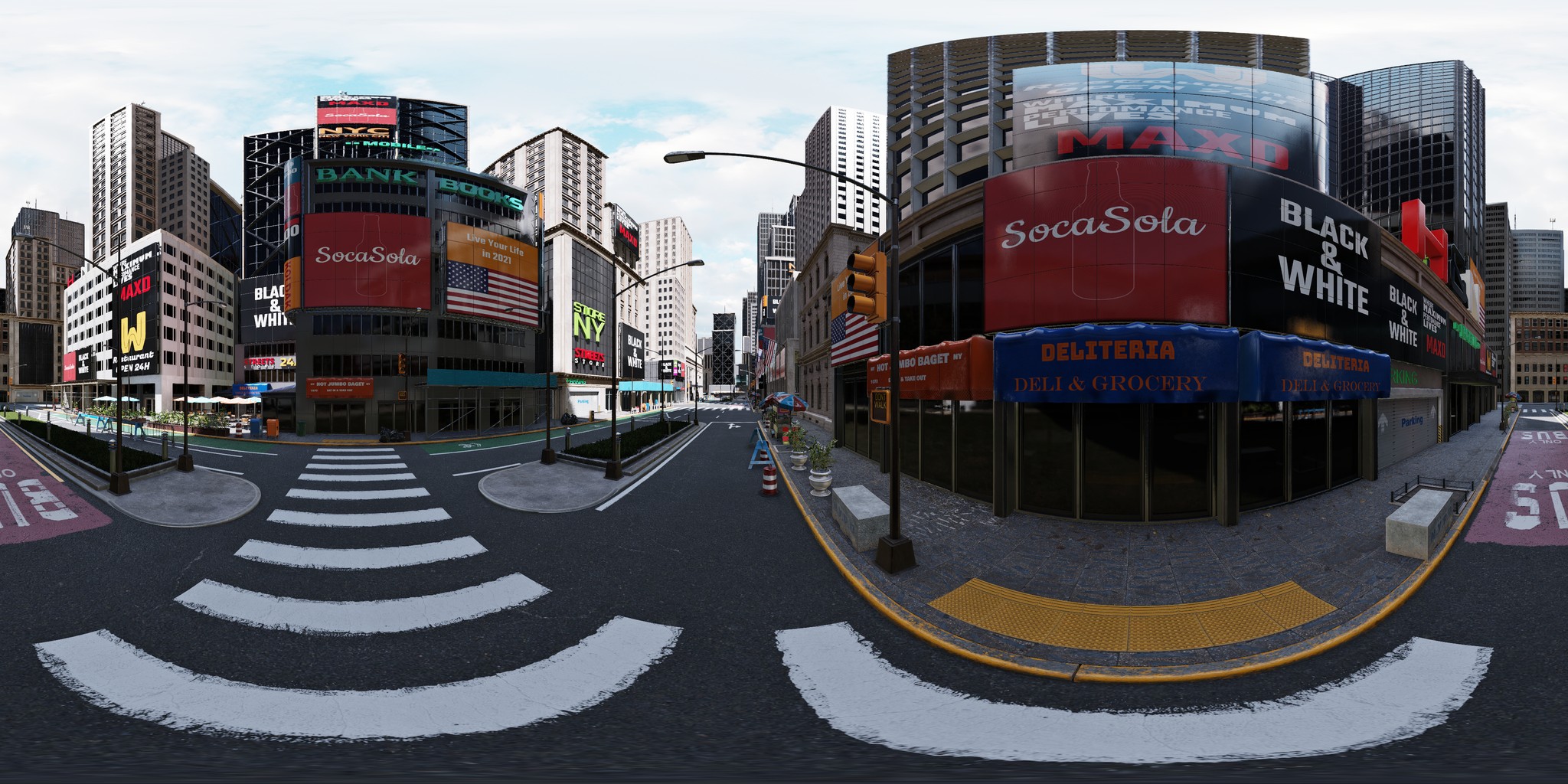}\hspace{0.01\linewidth}\includegraphics[width=0.326\linewidth]{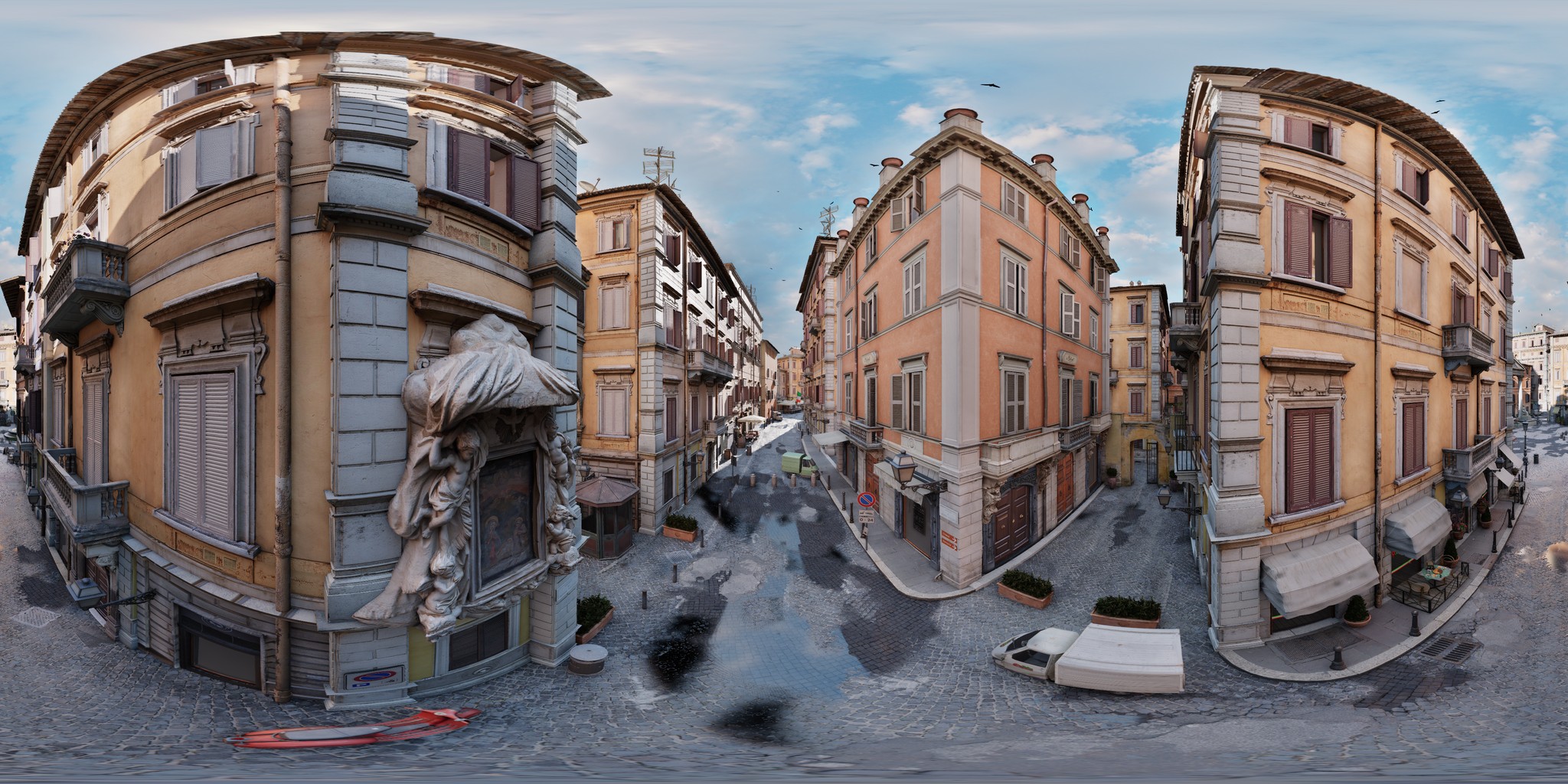}\\[4pt]
    \includegraphics[width=0.326\linewidth]{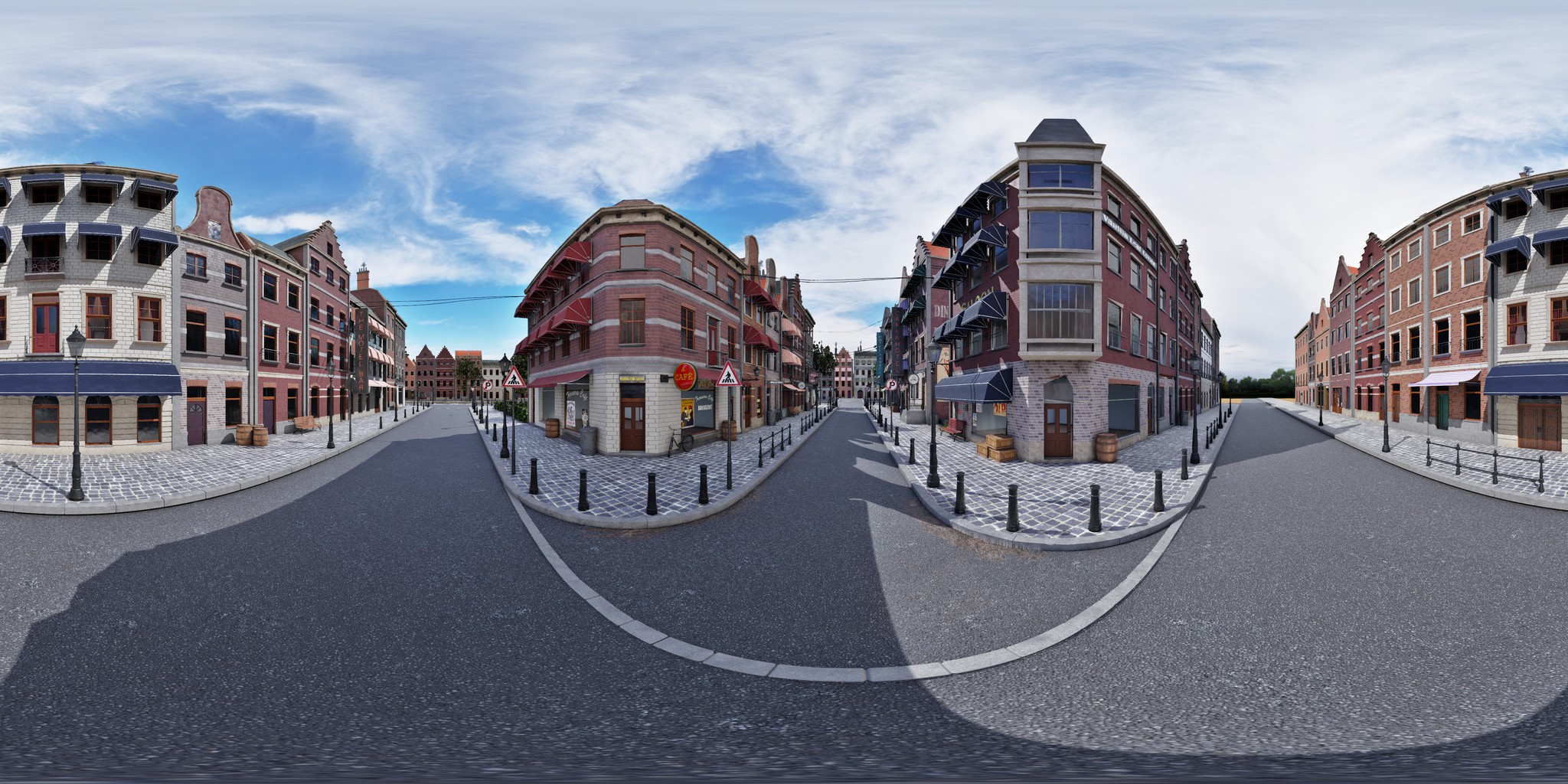}\hspace{0.01\linewidth}\includegraphics[width=0.326\linewidth]{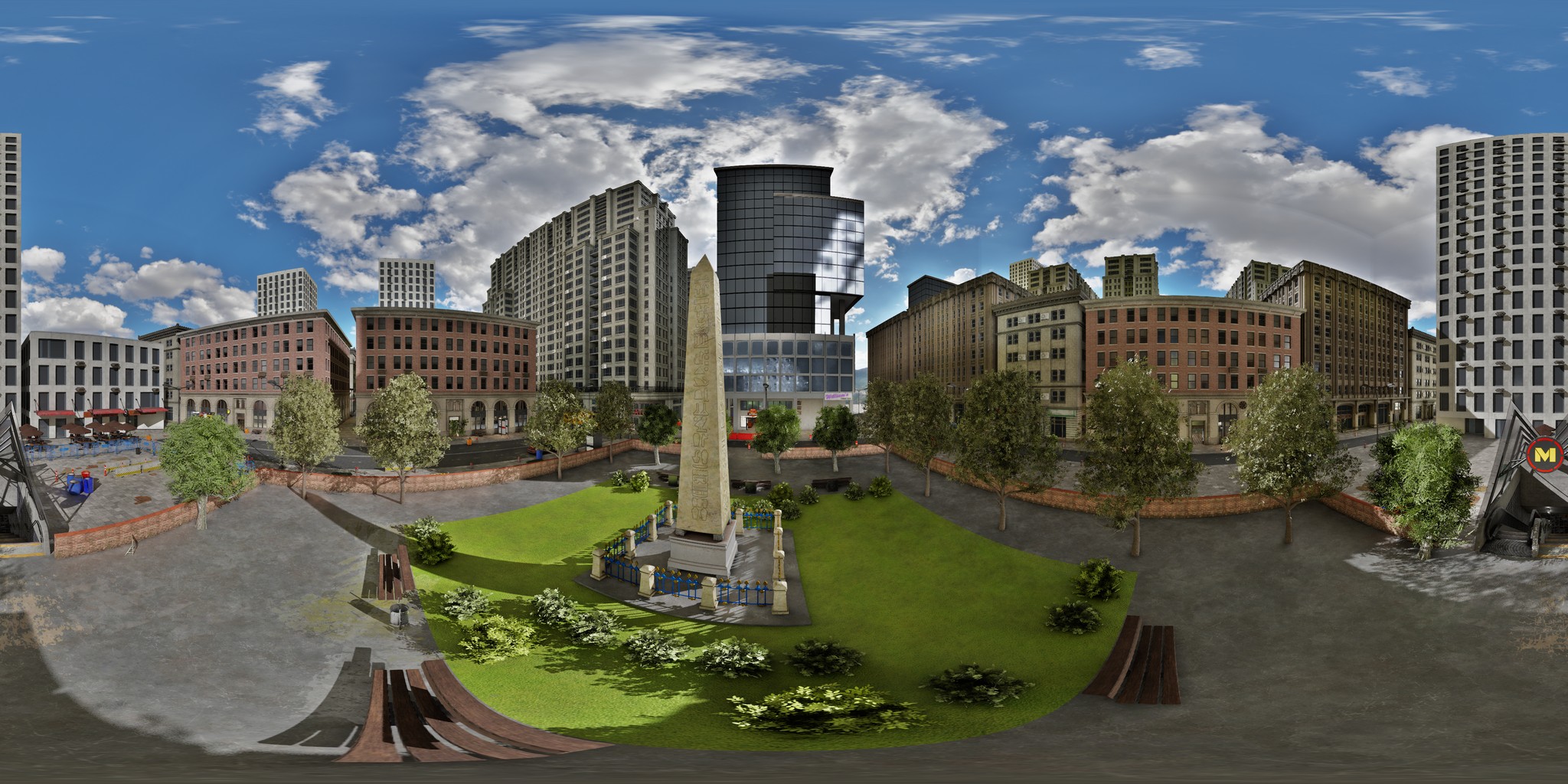}\hspace{0.01\linewidth}\includegraphics[width=0.326\linewidth]{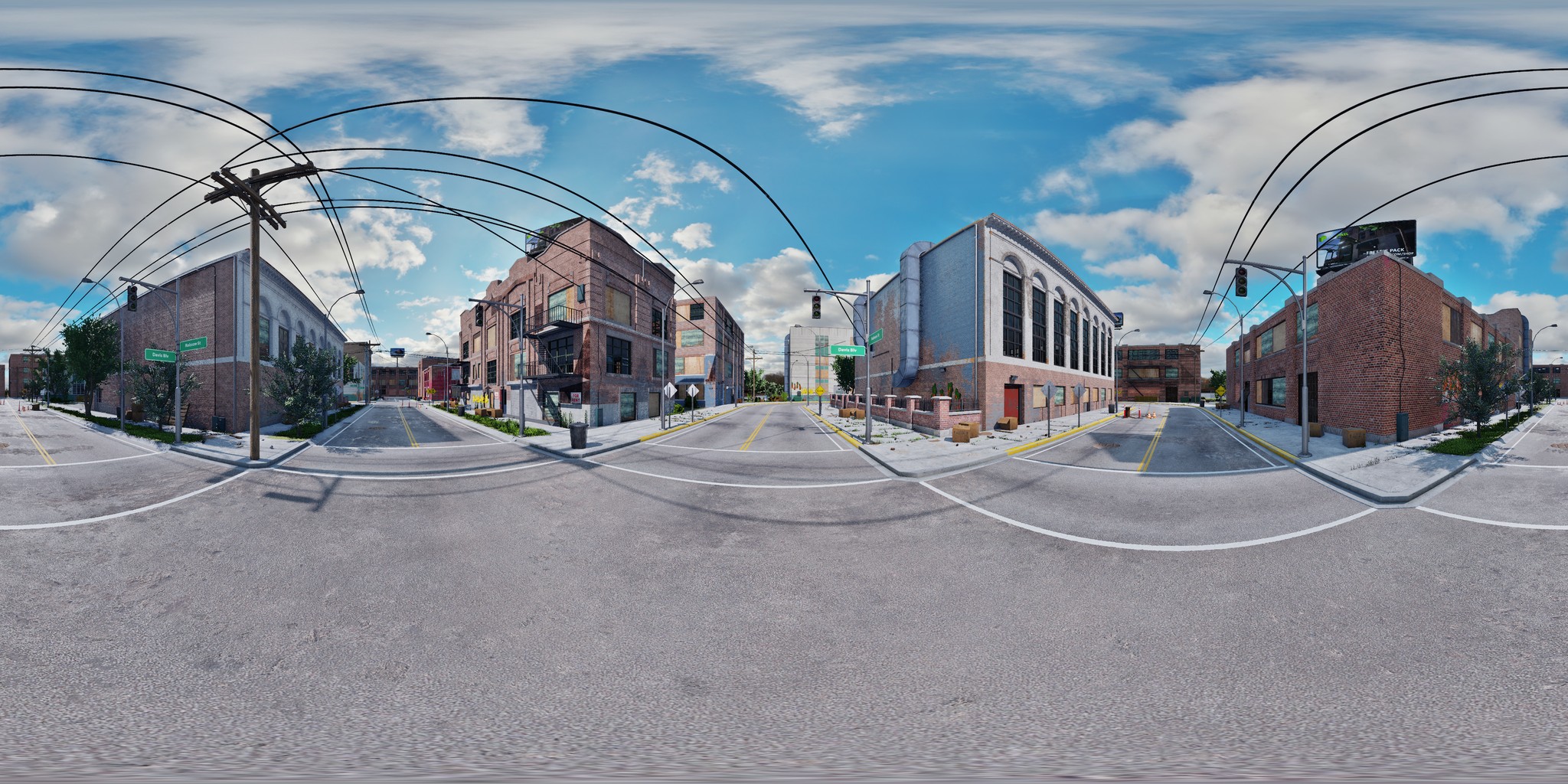}\\[4pt]
    \includegraphics[width=0.326\linewidth]{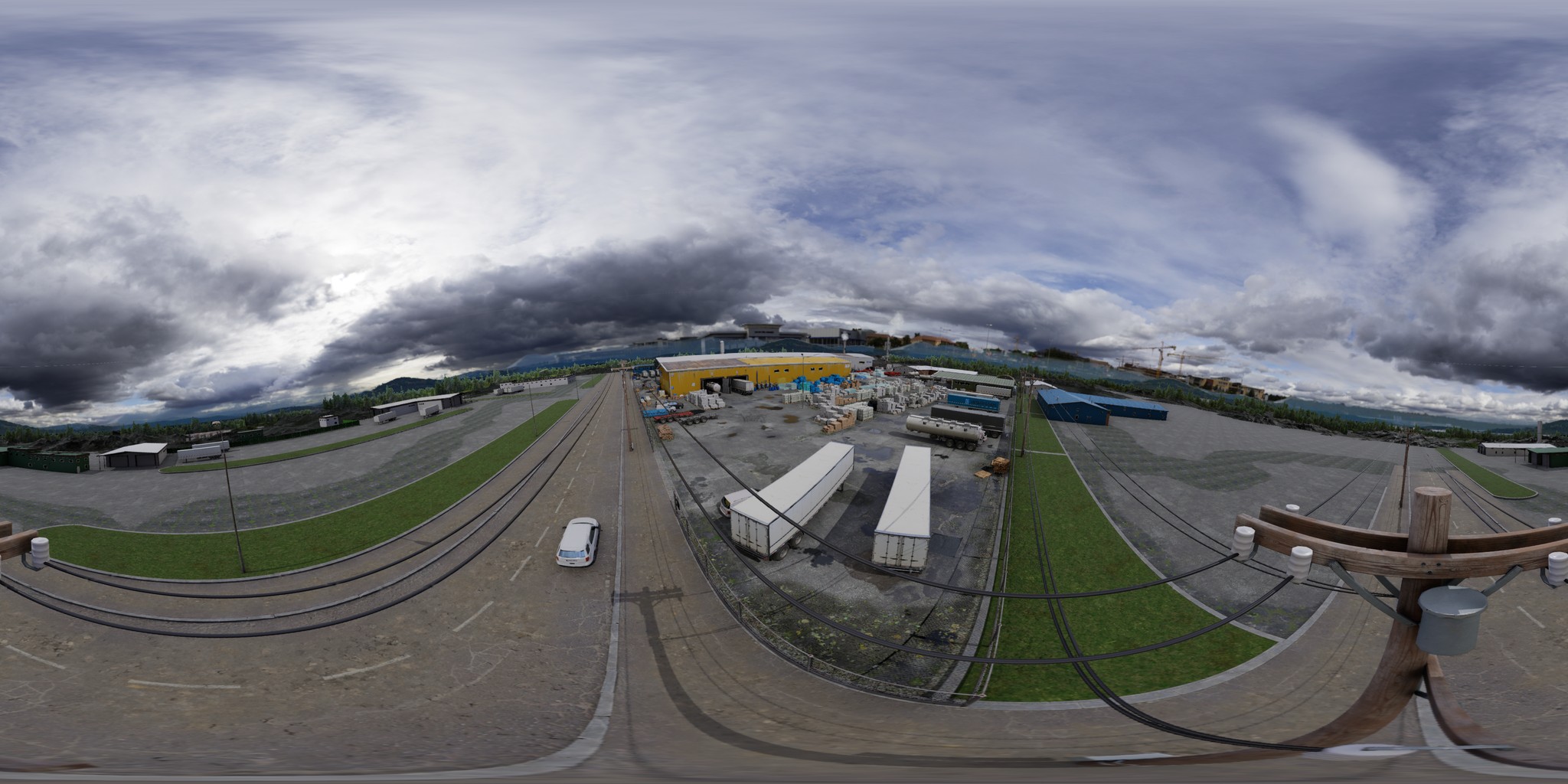}\hspace{0.01\linewidth}\includegraphics[width=0.326\linewidth]{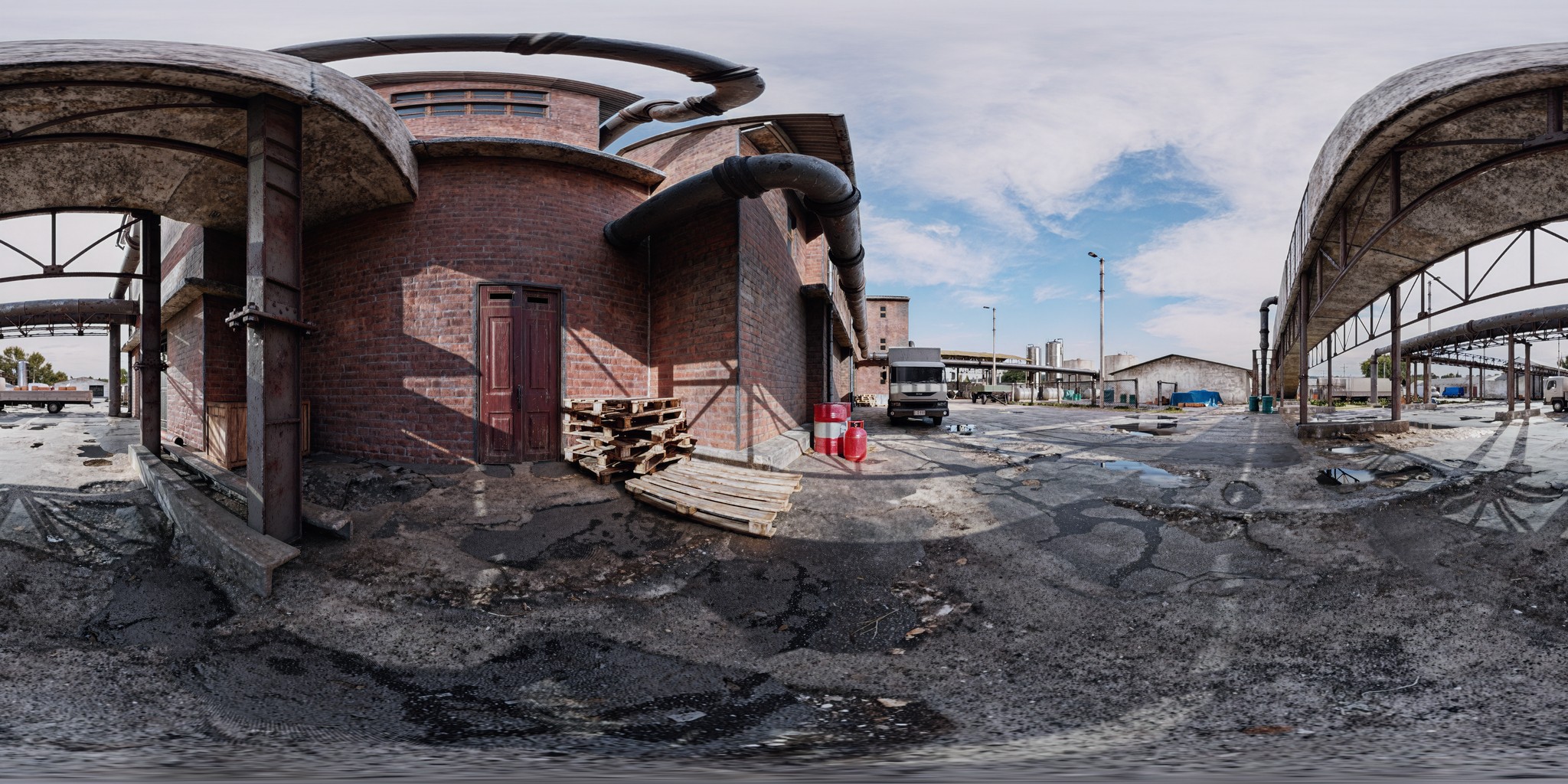}\hspace{0.01\linewidth}\includegraphics[width=0.326\linewidth]{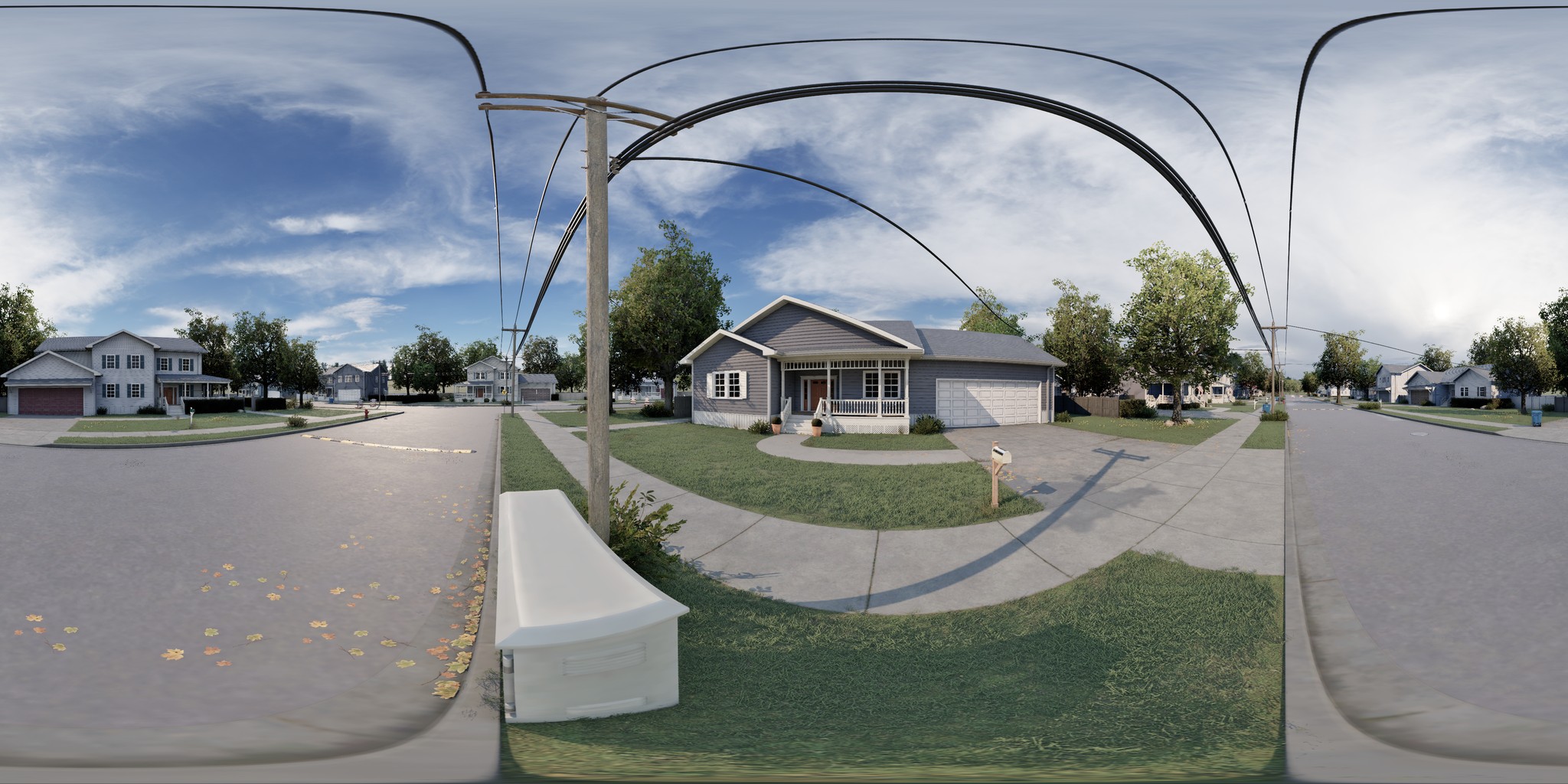}
  \caption{Equirectangular panoramas rendered in FAR26 scenes, covering city districts, parks, industrial areas, and residential neighborhoods.}
  \label{fig:far26}
\end{figure}

Table~\ref{tab:far26} lists the scenes ordered by scene scale, and Figure~\ref{fig:far26} shows panoramas rendered in several of them.

\begin{table}[t]
  \centering
  \caption{FAR26 scenes, ordered by scene scale $\mathrm{vol}(B)^{1/3}$ in meters.}
  \label{tab:far26}
  \footnotesize
  \setlength{\tabcolsep}{4pt}
  \begin{tabular}{@{}llr@{\hspace{14pt}}llr@{}}
    \toprule
    Scene & Type & $\mathrm{vol}(B)^{1/3}$ & Scene & Type & $\mathrm{vol}(B)^{1/3}$ \\
    \midrule
    Madrid Street & Urban & $113$ & Factory & Industrial & $272$ \\
    Factory Exterior & Industrial & $119$ & Modern Hospital & Urban & $310$ \\
    Industrial Harbour & Industrial & $153$ & Residential Houses & Residential & $311$ \\
    Industrial City & Industrial & $159$ & Airport & Airport & $316$ \\
    Old Factory & Industrial & $173$ & New York City & Urban & $343$ \\
    Modular European Town & Urban & $175$ & Miami Beach & Coastal & $394$ \\
    Park Island & Park & $187$ & Modular Neighborhood & Residential & $404$ \\
    Suburbs City Pack & Residential & $200$ & Seaside Town & Coastal & $444$ \\
    Rome & Urban & $211$ & Train Station & Station & $486$ \\
    Modern City & Urban & $237$ & Japanese City & Urban & $562$ \\
    \bottomrule
  \end{tabular}
\end{table}

\subsection{Experimental Details}
\label{app:exp-details}

\textbf{Datasets and sensors.} The Macarons++ scenes range from isolated statues to a river-spanning bridge and are deployed in our platform at metric scale. In the planner comparison, EPIC is a LiDAR-based exploration planner for large-scale environments ($50$\,m range, $\pm45^{\circ}$ vertical band, $40^{\circ}$ pitch); MAGICIAN, the state of the art on Macarons++, uses a $456\times256$ perspective camera with a $60^{\circ}$ field of view in its Macarons++ configuration; and FAR uses a $1036\times518$ ERP panorama with a $130$\,m depth range.

\textbf{Metrics.} The $10^{5}$ ground-truth points are sampled uniformly by area on the ground-truth mesh within the task boundary $B$ of each scene, and coverage is normalized by the visible surface ratio of each scene. Since flight distance dominates UAV acquisition cost, AUC is computed over path length rather than over time steps as in MAGICIAN, and a run that ends before the budget keeps its final coverage. For the fused point cloud, Rel measures the relative shape error, Acc and Comp the metric accuracy and completeness, and $F$@1m their balance at $1$\,m. For 3DGS, the ten test panoramas are selected by greedy coverage of the ground-truth surface, and all renders are scored inside the surface mask.

\textbf{Additional planning analysis.} With ground-truth depth, FAR flies a mean path of $1111$\,m; as Figure~\ref{fig:e1-traj}(a) shows, MAGICIAN repeatedly flies away from the structures, whereas EPIC winds densely over them. Under the FAR planner, PanoVGGT reaches $69.2\%$ coverage and $0.421$ AUC and flies a shorter mean path than our model ($822$\,m against $1017$\,m), while DAP reaches $13.8\%$ and $0.078$ despite the longest mean path ($2334$\,m).

\FloatBarrier
\subsection{\ql{Comparison with MapAnything}}
\label{app:mapanything}

\ql{We compare with MapAnything~\citep{keetha2025mapanything}, which accepts known intrinsics and metric poses. To accommodate its pinhole-camera input, each ERP frame is resampled into six $90^\circ$ cubemap faces with exact intrinsics and corresponding metric camera-to-world poses. Its radial depth is then resampled back to the ERP grid. Table~\ref{tab:mapanything} reports depth metrics before and after applying the same metric alignment used by our model.}

\begin{table}[h]
  \centering
  \caption{\ql{Depth comparison with MapAnything. Both methods receive the same metric poses. The upper group uses poses within the network only; the lower group additionally uses the same post-processing alignment. Best results within each group are in \textbf{bold}.}}
  \label{tab:mapanything}
  \footnotesize
  \setlength{\tabcolsep}{6pt}
  \begin{tabular}{lrrr}
    \toprule
    Method & AbsRel$\downarrow$ & RMSE (m)$\downarrow$ & $\delta_{1.25}\uparrow$ \\
    \midrule
    MapAnything (cubemap) & 0.3555 & 55.80 & 0.3481 \\
    Ours w/o alignment & \textbf{0.2073} & \textbf{37.72} & \textbf{0.5872} \\
    \midrule
    MapAnything (cubemap) + alignment & 0.2189 & 36.54 & 0.6385 \\
    Ours (SRA + alignment) & \textbf{0.1196} & \textbf{23.29} & \textbf{0.8647} \\
    \bottomrule
  \end{tabular}
\end{table}

\ql{Without alignment, our model performs better on all three metrics and outperforms MapAnything on all test scenes. Alignment improves MapAnything's AbsRel from $0.3555$ to $0.2189$, which remains approximately $83\%$ higher than our $0.1196$. Both methods receive the same metric poses: MapAnything processes perspective crops, whereas SRA encodes the metric camera position and viewing direction for each ray on the full panorama.}

\end{document}

%% file: math_commands.tex
\usepackage{amsmath,amsfonts,bm}

\def\eqref#1{equation~\ref{#1}}

\def\1{\bm{1}}

\DeclareMathAlphabet{\mathsfit}{\encodingdefault}{\sfdefault}{m}{sl}
\SetMathAlphabet{\mathsfit}{bold}{\encodingdefault}{\sfdefault}{bx}{n}













%% file: iclr2027_conference.bbl
\begin{thebibliography}{50}
\providecommand{\natexlab}[1]{#1}
\providecommand{\url}[1]{\texttt{#1}}
\expandafter\ifx\csname urlstyle\endcsname\relax
  \providecommand{\doi}[1]{doi: #1}\else
  \providecommand{\doi}{doi: \begingroup \urlstyle{rm}\Url}\fi

\bibitem[Bircher et~al.(2016)Bircher, Kamel, Alexis, Oleynikova, and
  Siegwart]{bircher2016nbvp}
Andreas Bircher, Mina Kamel, Kostas Alexis, Helen Oleynikova, and Roland
  Siegwart.
\newblock Receding horizon ``next-best-view'' planner for {3D} exploration.
\newblock In \emph{IEEE International Conference on Robotics and Automation
  ({ICRA})}, pp.\  1462--1468, 2016.

\bibitem[Cieslewski et~al.(2017)Cieslewski, Kaufmann, and
  Scaramuzza]{cieslewski2017rapid}
Titus Cieslewski, Elia Kaufmann, and Davide Scaramuzza.
\newblock Rapid exploration with multi-rotors: A frontier selection method for
  high speed flight.
\newblock In \emph{IEEE/RSJ International Conference on Intelligent Robots and
  Systems ({IROS})}, pp.\  2135--2142, 2017.

\bibitem[Deng et~al.(2026)Deng, Ti, Xu, Yang, and Xie]{deng2025vggtlong}
Kai Deng, Zexin Ti, Jiawei Xu, Jian Yang, and Jin Xie.
\newblock {VGGT-Long}: Chunk it, loop it, align it -- pushing {VGGT}'s limits
  on kilometer-scale long {RGB} sequences.
\newblock In \emph{IEEE International Conference on Robotics and Automation
  ({ICRA})}, 2026.

\bibitem[Gava et~al.(2023)Gava, Mukunda, Habtegebrial, Raue, Palacio, and
  Dengel]{gava2023sphereglue}
Christiano Gava, Vishal Mukunda, Tewodros Habtegebrial, Federico Raue,
  Sebastian Palacio, and Andreas Dengel.
\newblock {SphereGlue}: Learning keypoint matching on high resolution spherical
  images.
\newblock In \emph{Proceedings of the IEEE/CVF Conference on Computer Vision
  and Pattern Recognition ({CVPR}) Workshops}, pp.\  6134--6144, 2023.

\bibitem[Ge et~al.(2026)Ge, Pan, Zhang, Li, Zhang, Zhang, Wan, Lin, Zhang,
  Liang, Li, Jiang, Du, Yang, and Qi]{ge2025airsim360}
Xian Ge, Yuling Pan, Yuhang Zhang, Xiang Li, Weijun Zhang, Dizhe Zhang,
  Zhaoliang Wan, Xin Lin, Xiangkai Zhang, Juntao Liang, Xiangtai Li, Wenjie
  Jiang, Bo~Du, Ming-Hsuan Yang, and Lu~Qi.
\newblock {AirSim360}: A panoramic simulation platform within drone view.
\newblock In \emph{Proceedings of the IEEE/CVF Conference on Computer Vision
  and Pattern Recognition ({CVPR})}, pp.\  26931--26940, 2026.

\bibitem[Geng et~al.(2025)Geng, Ning, Zhang, and Zhou]{geng2024epic}
Shuang Geng, Zelin Ning, Fu~Zhang, and Boyu Zhou.
\newblock {EPIC}: A lightweight {LiDAR}-based {AAV} exploration framework for
  large-scale scenarios.
\newblock \emph{IEEE Robotics and Automation Letters ({RA-L})}, 10\penalty0
  (5):\penalty0 5090--5097, 2025.

\bibitem[Gu{\'e}don et~al.(2023)Gu{\'e}don, Monnier, Monasse, and
  Lepetit]{guedon2023macarons}
Antoine Gu{\'e}don, Tom Monnier, Pascal Monasse, and Vincent Lepetit.
\newblock {MACARONS}: Mapping and coverage anticipation with {RGB} online
  self-supervision.
\newblock In \emph{Proceedings of the IEEE/CVF Conference on Computer Vision
  and Pattern Recognition ({CVPR})}, pp.\  940--951, 2023.

\bibitem[Guo et~al.(2026)Guo, Chao, Wang, Zhao, Dai, Zhang, Yu, and
  Shi]{guo2026panovggt}
Yijing Guo, Mengjun Chao, Luo Wang, Tianyang Zhao, Haizhao Dai, Yingliang
  Zhang, Jingyi Yu, and Yujiao Shi.
\newblock {PanoVGGT}: Feed-forward {3D} reconstruction from panoramic imagery.
\newblock In \emph{Proceedings of the IEEE/CVF Conference on Computer Vision
  and Pattern Recognition ({CVPR})}, pp.\  36444--36453, 2026.

\bibitem[Hardouin et~al.(2020)Hardouin, Moras, Morbidi, Marzat, and
  Mouaddib]{hardouin2020nbv}
Guillaume Hardouin, Julien Moras, Fabio Morbidi, Julien Marzat, and El~Mustapha
  Mouaddib.
\newblock Next-best-view planning for surface reconstruction of large-scale
  {3D} environments with multiple {UAVs}.
\newblock In \emph{IEEE/RSJ International Conference on Intelligent Robots and
  Systems ({IROS})}, pp.\  1567--1574, 2020.

\bibitem[Hornung et~al.(2013)Hornung, Wurm, Bennewitz, Stachniss, and
  Burgard]{hornung2013octomap}
Armin Hornung, Kai~M. Wurm, Maren Bennewitz, Cyrill Stachniss, and Wolfram
  Burgard.
\newblock {OctoMap}: An efficient probabilistic {3D} mapping framework based on
  octrees.
\newblock \emph{Autonomous Robots}, 34\penalty0 (3):\penalty0 189--206, 2013.

\bibitem[Isler et~al.(2016)Isler, Sabzevari, Delmerico, and
  Scaramuzza]{isler2016information}
Stefan Isler, Reza Sabzevari, Jeffrey Delmerico, and Davide Scaramuzza.
\newblock An information gain formulation for active volumetric {3D}
  reconstruction.
\newblock In \emph{IEEE International Conference on Robotics and Automation
  ({ICRA})}, pp.\  3477--3484, 2016.

\bibitem[Jiang et~al.(2021)Jiang, Sheng, Zhu, Dong, and
  Huang]{jiang2021unifuse}
Hualie Jiang, Zhe Sheng, Siyu Zhu, Zilong Dong, and Rui Huang.
\newblock {UniFuse}: Unidirectional fusion for 360$^{\circ}$ panorama depth
  estimation.
\newblock \emph{IEEE Robotics and Automation Letters ({RA-L})}, 6\penalty0
  (2):\penalty0 1519--1526, 2021.

\bibitem[Jiang et~al.(2024)Jiang, Lei, and Daniilidis]{jiang2024fisherrf}
Wen Jiang, Boshu Lei, and Kostas Daniilidis.
\newblock {FisherRF}: Active view selection and mapping with radiance fields
  using {Fisher} information.
\newblock In \emph{European Conference on Computer Vision ({ECCV})}, pp.\
  422--440, 2024.

\bibitem[Jung et~al.(2026)Jung, Choi, Qureshi, Jeong, Manocha, and
  Yeon]{wid3r2026}
Dongki Jung, Jaehoon Choi, Adil Qureshi, Somi Jeong, Dinesh Manocha, and Suyong
  Yeon.
\newblock {Wid3R}: Wide field-of-view {3D} reconstruction via camera model
  conditioning.
\newblock In \emph{European Conference on Computer Vision ({ECCV})}, pp.\
  665--684, 2026.

\bibitem[Keetha et~al.(2026)Keetha, M{\"u}ller, Sch{\"o}nberger, Porzi, Zhang,
  Fischer, Knapitsch, Zauss, Weber, Antunes, Luiten, Lopez-Antequera,
  Rota~Bul{\`o}, Richardt, Ramanan, Scherer, and
  Kontschieder]{keetha2025mapanything}
Nikhil Keetha, Norman M{\"u}ller, Johannes Sch{\"o}nberger, Lorenzo Porzi,
  Yuchen Zhang, Tobias Fischer, Arno Knapitsch, Duncan Zauss, Ethan Weber,
  Nelson Antunes, Jonathon Luiten, Manuel Lopez-Antequera, Samuel
  Rota~Bul{\`o}, Christian Richardt, Deva Ramanan, Sebastian Scherer, and Peter
  Kontschieder.
\newblock {MapAnything}: Universal feed-forward metric {3D} reconstruction.
\newblock In \emph{International Conference on {3D} Vision ({3DV})}, pp.\
  499--509, 2026.

\bibitem[Kerbl et~al.(2023)Kerbl, Kopanas, Leimkuehler, and
  Drettakis]{kerbl2023gaussian}
Bernhard Kerbl, Georgios Kopanas, Thomas Leimkuehler, and George Drettakis.
\newblock {3D} gaussian splatting for real-time radiance field rendering.
\newblock \emph{ACM Transactions on Graphics ({TOG})}, 42\penalty0 (4), 2023.

\bibitem[Leroy et~al.(2024)Leroy, Cabon, and Revaud]{leroy2024mast3r}
Vincent Leroy, Yohann Cabon, and Jerome Revaud.
\newblock Grounding image matching in {3D} with {MASt3R}.
\newblock In \emph{European Conference on Computer Vision ({ECCV})}, pp.\
  71--91, 2024.

\bibitem[Li et~al.(2025{\natexlab{a}})Li, Hahlbohm, Scholz, Eisemann, Tauscher,
  and Magnor]{li2025spags}
Junbo Li, Florian Hahlbohm, Timon Scholz, Martin Eisemann, Jan-Philipp
  Tauscher, and Marcus Magnor.
\newblock {SPaGS}: Fast and accurate {3D} {Gaussian} splatting for spherical
  panoramas.
\newblock \emph{Computer Graphics Forum}, 44\penalty0 (4), 2025{\natexlab{a}}.
\newblock \doi{10.1111/cgf.70171}.

\bibitem[Li et~al.(2025{\natexlab{b}})Li, Yi, Liu, Gao, Ma, and
  Kanazawa]{li2025prope}
Ruilong Li, Brent Yi, Junchen Liu, Hang Gao, Yi~Ma, and Angjoo Kanazawa.
\newblock Cameras as relative positional encoding.
\newblock In \emph{Advances in Neural Information Processing Systems
  ({NeurIPS})}, volume~38, pp.\  18020--18045, 2025{\natexlab{b}}.

\bibitem[Li et~al.(2026{\natexlab{a}})Li, Gu{\'e}don, Chen, and
  Lepetit]{li2026magician}
Shiyao Li, Antoine Gu{\'e}don, Shizhe Chen, and Vincent Lepetit.
\newblock {MAGICIAN}: Efficient long-term planning with imagined gaussians for
  active mapping.
\newblock In \emph{Proceedings of the IEEE/CVF Conference on Computer Vision
  and Pattern Recognition ({CVPR})}, pp.\  21606--21615, 2026{\natexlab{a}}.

\bibitem[Li et~al.(2026{\natexlab{b}})Li, Li, Wu, Rao, Zhang, Hui, and
  Pan]{argus2026}
Xi~Li, Linyuan Li, Yan Wu, Tong Rao, Kai Zhang, Xinchen Hui, and Cihui Pan.
\newblock {Argus}: Metric panoramic {3D} reconstruction for indoor scenes.
\newblock In \emph{European Conference on Computer Vision ({ECCV})}, pp.\
  628--647, 2026{\natexlab{b}}.

\bibitem[Lin et~al.(2026)Lin, Song, Zhang, Lu, Li, Du, Yang, Nguyen, and
  Qi]{lin2026dap}
Xin Lin, Meixi Song, Dizhe Zhang, Wenxuan Lu, Haodong Li, Bo~Du, Ming-Hsuan
  Yang, Truong Nguyen, and Lu~Qi.
\newblock Depth any panoramas: A foundation model for panoramic depth
  estimation.
\newblock In \emph{Proceedings of the IEEE/CVF Conference on Computer Vision
  and Pattern Recognition ({CVPR})}, pp.\  26835--26844, 2026.

\bibitem[Liu et~al.(2024)Liu, Feng, Xu, Ning, Xu, and Shen]{liu2024omninxt}
Peize Liu, Chen Feng, Yang Xu, Yan Ning, Hao Xu, and Shaojie Shen.
\newblock {OmniNxt}: A fully open-source and compact aerial robot with
  omnidirectional visual perception.
\newblock In \emph{IEEE/RSJ International Conference on Intelligent Robots and
  Systems ({IROS})}, pp.\  10605--10612, 2024.

\bibitem[Miyato et~al.(2024)Miyato, Jaeger, Welling, and Geiger]{miyato2024gta}
Takeru Miyato, Bernhard Jaeger, Max Welling, and Andreas Geiger.
\newblock {GTA}: A geometry-aware attention mechanism for multi-view
  transformers.
\newblock In \emph{International Conference on Learning Representations
  ({ICLR})}, 2024.

\bibitem[Ou et~al.(2026)Ou, Cao, Ren, Li, Zhu, Hua, Zhang, Xiong, and
  Zhao]{ou2026holo360d}
Jing Ou, Zidong Cao, Yinrui Ren, Zhuoxiao Li, Jinjing Zhu, Tongyan Hua, Shuai
  Zhang, Hui Xiong, and Wufan Zhao.
\newblock {Holo360D}: A large-scale real-world dataset with continuous
  trajectories for advancing panoramic {3D} reconstruction and beyond.
\newblock In \emph{European Conference on Computer Vision ({ECCV})}, 2026.

\bibitem[Ren et~al.(2026)Ren, Wen, Fang, and Lu]{ren2026fastgs}
Shiwei Ren, Tianci Wen, Yongchun Fang, and Biao Lu.
\newblock {FastGS}: Training {3D} {Gaussian} splatting in 100 seconds.
\newblock In \emph{Proceedings of the IEEE/CVF Conference on Computer Vision
  and Pattern Recognition ({CVPR})}, pp.\  26094--26103, 2026.

\bibitem[Roberts et~al.(2017)Roberts, Shah, Dey, Truong, Sinha, Kapoor,
  Hanrahan, and Joshi]{roberts2017submodular}
Mike Roberts, Shital Shah, Debadeepta Dey, Anh Truong, Sudipta Sinha, Ashish
  Kapoor, Pat Hanrahan, and Neel Joshi.
\newblock Submodular trajectory optimization for aerial {3D} scanning.
\newblock In \emph{Proceedings of the IEEE International Conference on Computer
  Vision ({ICCV})}, pp.\  5334--5343, 2017.

\bibitem[Senarathne \& Wang(2016)Senarathne and Wang]{senarathne2016surface}
P.~G. C.~N. Senarathne and Danwei Wang.
\newblock Towards autonomous {3D} exploration using surface frontiers.
\newblock In \emph{IEEE International Symposium on Safety, Security, and Rescue
  Robotics ({SSRR})}, pp.\  34--41, 2016.

\bibitem[Shen et~al.(2022)Shen, Lin, Liao, Nie, Zheng, and
  Zhao]{shen2022panoformer}
Zhijie Shen, Chunyu Lin, Kang Liao, Lang Nie, Zishuo Zheng, and Yao Zhao.
\newblock {PanoFormer}: Panorama transformer for indoor 360$^{\circ}$ depth
  estimation.
\newblock In \emph{European Conference on Computer Vision ({ECCV})}, pp.\
  195--211, 2022.

\bibitem[Smith et~al.(2018)Smith, Moehrle, Goesele, and
  Heidrich]{smith2018aerial}
Neil Smith, Nils Moehrle, Michael Goesele, and Wolfgang Heidrich.
\newblock Aerial path planning for urban scene reconstruction: A continuous
  optimization method and benchmark.
\newblock \emph{ACM Transactions on Graphics ({TOG})}, 37\penalty0 (6), 2018.

\bibitem[Song \& Jo(2018)Song and Jo]{song2018surface}
Soohwan Song and Sungho Jo.
\newblock Surface-based exploration for autonomous {3D} modeling.
\newblock In \emph{IEEE International Conference on Robotics and Automation
  ({ICRA})}, pp.\  4319--4326, 2018.

\bibitem[Wang et~al.(2020)Wang, Yeh, Sun, Chiu, and Tsai]{wang2020bifuse}
Fu-En Wang, Yu-Hsuan Yeh, Min Sun, Wei-Chen Chiu, and Yi-Hsuan Tsai.
\newblock {BiFuse}: Monocular 360 depth estimation via bi-projection fusion.
\newblock In \emph{Proceedings of the IEEE/CVF Conference on Computer Vision
  and Pattern Recognition ({CVPR})}, pp.\  459--468, 2020.

\bibitem[Wang \& Agapito(2025)Wang and Agapito]{wang2025spann3r}
Hengyi Wang and Lourdes Agapito.
\newblock {3D} reconstruction with spatial memory.
\newblock In \emph{International Conference on {3D} Vision ({3DV})}, pp.\
  78--89, 2025.

\bibitem[Wang \& Agapito(2026)Wang and Agapito]{wang2026amb3r}
Hengyi Wang and Lourdes Agapito.
\newblock {AMB3R}: Accurate feed-forward metric-scale {3D} reconstruction with
  backend.
\newblock In \emph{Proceedings of the IEEE/CVF Conference on Computer Vision
  and Pattern Recognition ({CVPR})}, pp.\  14612--14625, 2026.

\bibitem[Wang et~al.(2025{\natexlab{a}})Wang, Chen, Karaev, Vedaldi, Rupprecht,
  and Novotny]{wang2025vggt}
Jianyuan Wang, Minghao Chen, Nikita Karaev, Andrea Vedaldi, Christian
  Rupprecht, and David Novotny.
\newblock {VGGT}: Visual geometry grounded transformer.
\newblock In \emph{Proceedings of the IEEE/CVF Conference on Computer Vision
  and Pattern Recognition ({CVPR})}, pp.\  5294--5306, 2025{\natexlab{a}}.

\bibitem[Wang et~al.(2026{\natexlab{a}})Wang, Chen, Zhang, Karaev,
  Schoenberger, Labatut, Bojanowski, Novotny, Vedaldi, and
  Rupprecht]{wang2026vggtomega}
Jianyuan Wang, Minghao Chen, Shangzhan Zhang, Nikita Karaev, Johannes
  Schoenberger, Patrick Labatut, Piotr Bojanowski, David Novotny, Andrea
  Vedaldi, and Christian Rupprecht.
\newblock {VGGT}-{$\Omega$}.
\newblock In \emph{Proceedings of the IEEE/CVF Conference on Computer Vision
  and Pattern Recognition ({CVPR})}, pp.\  21486--21499, 2026{\natexlab{a}}.

\bibitem[Wang et~al.(2025{\natexlab{b}})Wang, Zhang, Holynski, Efros, and
  Kanazawa]{wang2025cut3r}
Qianqian Wang, Yifei Zhang, Aleksander Holynski, Alexei~A. Efros, and Angjoo
  Kanazawa.
\newblock Continuous {3D} perception model with persistent state.
\newblock In \emph{Proceedings of the IEEE/CVF Conference on Computer Vision
  and Pattern Recognition ({CVPR})}, pp.\  10510--10522, 2025{\natexlab{b}}.

\bibitem[Wang et~al.(2024)Wang, Leroy, Cabon, Chidlovskii, and
  Revaud]{wang2023dustr}
Shuzhe Wang, Vincent Leroy, Yohann Cabon, Boris Chidlovskii, and Jerome Revaud.
\newblock {DUSt3R}: Geometric {3D} vision made easy.
\newblock In \emph{Proceedings of the IEEE/CVF Conference on Computer Vision
  and Pattern Recognition ({CVPR})}, pp.\  20697--20709, 2024.

\bibitem[Wang et~al.(2026{\natexlab{b}})Wang, Zhou, Zhu, Chang, Zhou, Li, Chen,
  Pang, Shen, and He]{wang2025pi3}
Yifan Wang, Jianjun Zhou, Haoyi Zhu, Wenzheng Chang, Yang Zhou, Zizun Li, Junyi
  Chen, Jiangmiao Pang, Chunhua Shen, and Tong He.
\newblock {$\pi^3$}: Permutation-equivariant visual geometry learning.
\newblock In \emph{International Conference on Learning Representations
  ({ICLR})}, 2026{\natexlab{b}}.

\bibitem[Wang et~al.(2026{\natexlab{c}})Wang, Luo, Sun, Ma, Guo, and
  Zhou]{wang2026palm}
Zirui Wang, Xinjia Luo, Haotian Sun, Jun Ma, Jian Guo, and Boyu Zhou.
\newblock Palm-sized omnidirectional vision-based {UAV} exploration with sparse
  topological map guidance.
\newblock \emph{arXiv preprint arXiv:2605.07275}, 2026{\natexlab{c}}.

\bibitem[Wu et~al.(2024)Wu, Jiang, Wang, Liu, Liu, Qiao, Ouyang, He, and
  Zhao]{wu2024ptv3}
Xiaoyang Wu, Li~Jiang, Peng-Shuai Wang, Zhijian Liu, Xihui Liu, Yu~Qiao, Wanli
  Ouyang, Tong He, and Hengshuang Zhao.
\newblock Point transformer v3: Simpler faster stronger.
\newblock In \emph{Proceedings of the IEEE/CVF Conference on Computer Vision
  and Pattern Recognition ({CVPR})}, pp.\  4840--4851, 2024.

\bibitem[Wu et~al.(2025)Wu, Zheng, Zhou, and Lu]{wu2025point3r}
Yuqi Wu, Wenzhao Zheng, Jie Zhou, and Jiwen Lu.
\newblock {Point3R}: Streaming {3D} reconstruction with explicit spatial
  pointer memory.
\newblock In \emph{Advances in Neural Information Processing Systems
  ({NeurIPS})}, volume~38, pp.\  77686--77710, 2025.

\bibitem[Xie et~al.(2026)Xie, Yang, Jin, Cai, Yin, Ren, Zhang, Hua, Peng, Guo,
  and Zhou]{xie2026scal3r}
Tao Xie, Peishan Yang, Yudong Jin, Yingfeng Cai, Wei Yin, Weiqiang Ren, Qian
  Zhang, Wei Hua, Sida Peng, Xiaoyang Guo, and Xiaowei Zhou.
\newblock {Scal3R}: Scalable test-time training for large-scale {3D}
  reconstruction.
\newblock In \emph{Proceedings of the IEEE/CVF Conference on Computer Vision
  and Pattern Recognition ({CVPR})}, pp.\  21760--21771, 2026.

\bibitem[Yamauchi(1997)]{yamauchi1997frontier}
Brian Yamauchi.
\newblock A frontier-based approach for autonomous exploration.
\newblock In \emph{Proceedings of the 1997 IEEE International Symposium on
  Computational Intelligence in Robotics and Automation ({CIRA})}, pp.\
  146--151, 1997.

\bibitem[Zhang et~al.(2026{\natexlab{a}})Zhang, Li, Wei, Cao, Gambardella,
  Phung, and Cai]{zhang2026ucpe}
Cheng Zhang, Boying Li, Meng Wei, Yan-Pei Cao, Camilo~Cruz Gambardella, Dinh
  Phung, and Jianfei Cai.
\newblock Unified camera positional encoding for controlled video generation.
\newblock In \emph{Proceedings of the IEEE/CVF Conference on Computer Vision
  and Pattern Recognition ({CVPR})}, pp.\  38027--38037, 2026{\natexlab{a}}.

\bibitem[Zhang et~al.(2026{\natexlab{b}})Zhang, Herrmann, Hur, Sun, Yang, Cole,
  Darrell, and Sun]{zhang2026loger}
Junyi Zhang, Charles Herrmann, Junhwa Hur, Chen Sun, Ming-Hsuan Yang, Forrester
  Cole, Trevor Darrell, and Deqing Sun.
\newblock {LoGeR}: Long-context geometric reconstruction with hybrid memory.
\newblock In \emph{European Conference on Computer Vision ({ECCV})},
  2026{\natexlab{b}}.

\bibitem[Zhang et~al.(2024)Zhang, Feng, Li, Zheng, Luo, Wang, Zhou, Shen, and
  Zhou]{zhang2024soar}
Mingjie Zhang, Chen Feng, Zengzhi Li, Guiyong Zheng, Yiming Luo, Zhu Wang,
  Jinni Zhou, Shaojie Shen, and Boyu Zhou.
\newblock {SOAR}: Simultaneous exploration and photographing with heterogeneous
  {UAVs} for fast autonomous reconstruction.
\newblock In \emph{IEEE/RSJ International Conference on Intelligent Robots and
  Systems ({IROS})}, pp.\  10975--10982, 2024.

\bibitem[Zhou et~al.(2021)Zhou, Zhang, Chen, and Shen]{zhou2021fuel}
Boyu Zhou, Yichen Zhang, Xinyi Chen, and Shaojie Shen.
\newblock {FUEL}: Fast {UAV} exploration using incremental frontier structure
  and hierarchical planning.
\newblock \emph{IEEE Robotics and Automation Letters ({RA-L})}, 6\penalty0
  (2):\penalty0 779--786, 2021.

\bibitem[Zhuo et~al.(2026)Zhuo, Zheng, Guo, Wu, Zhou, and
  Lu]{zhuo2025streamvggt}
Dong Zhuo, Wenzhao Zheng, Jiahe Guo, Yuqi Wu, Jie Zhou, and Jiwen Lu.
\newblock Streaming visual geometry transformer.
\newblock In \emph{International Conference on Learning Representations
  ({ICLR})}, 2026.

\bibitem[Zioulis et~al.(2018)Zioulis, Karakottas, Zarpalas, and
  Daras]{zioulis2018omnidepth}
Nikolaos Zioulis, Antonis Karakottas, Dimitrios Zarpalas, and Petros Daras.
\newblock {OmniDepth}: Dense depth estimation for indoors spherical panoramas.
\newblock In \emph{European Conference on Computer Vision ({ECCV})}, pp.\
  453--471, 2018.

\end{thebibliography}
